\documentclass{article} 
\usepackage{iclr2027_conference,times}

\usepackage{amsmath,amsfonts,bm}

\def\eqref#1{equation~\ref{#1}}

\def\1{\bm{1}}

\def\eps{{\epsilon}}

\DeclareMathAlphabet{\mathsfit}{\encodingdefault}{\sfdefault}{m}{sl}
\SetMathAlphabet{\mathsfit}{bold}{\encodingdefault}{\sfdefault}{bx}{n}

\newcommand{\KL}{D_{\mathrm{KL}}}

\newcommand{\pol}{\pi_{\theta}}          
\newcommand{\fut}[1]{f(\tau_{>#1})}      
\newcommand{\hratio}{\rho}               
\DeclareMathOperator{\clip}{clip}
\newcommand{\zscore}{\mathcal{Z}}        
\DeclareMathOperator{\MC}{MC}            

\usepackage{hyperref}
\usepackage{url}
\usepackage{etoc}
\usepackage{textcomp} 
\usepackage{xcolor}
\usepackage{colortbl}
\usepackage{placeins}

\definecolor{examinecolor}{HTML}{4C72B0}
\newcommand{\colorswatch}[1]{\textcolor{#1}{\rule{1.4ex}{1.4ex}}}
\newcommand{\deltaup}[1]{\textcolor{green!50!black}{$+#1$}}
\newcommand{\deltadown}[1]{\textcolor{red!75!black}{$-#1$}}
\usepackage{amsthm}
\newtheorem{proposition}{Proposition}
\usepackage{algorithm}
\usepackage{algpseudocode}
\usepackage{setspace}
\usepackage{booktabs}
\usepackage{multirow}
\usepackage{graphicx}
\usepackage{caption}

\usepackage[most]{tcolorbox}
\definecolor{contribframe}{HTML}{8AAAD1}
\definecolor{contribbg}{HTML}{F5F8FC}
\newtcolorbox{mainbox}[1][]{%
  colframe=contribframe,
  colback=contribbg,
  boxrule=0.6pt,
  arc=2pt,
  breakable,
  before upper={\textbf{Main Contributions.}\par\smallskip},
  #1
}
\definecolor{eqbg}{HTML}{FBF7EF}\definecolor{eqframe}{HTML}{C9A96E}\definecolor{eqhl}{HTML}{F3E2BD}
\newtcolorbox{eqbox}[1][]{colback=eqbg, colframe=eqframe, boxrule=0.5pt, arc=2pt,
  left=4pt, right=4pt, top=-3pt, bottom=1pt, before skip=6pt, after skip=6pt, #1}
\newcommand{\hlbox}[2][eqhl]{{\setlength{\fboxsep}{1.5pt}\colorbox{#1}{$\displaystyle #2$}}}
\definecolor{algcmt}{HTML}{7A7A7A}
\definecolor{amberdk}{HTML}{9A5B13}
\algrenewcommand\algorithmiccomment[1]{\hfill{\color{algcmt}$\triangleright$ \textit{#1}}}
\newcommand{\algadd}[1]{{\color{eqframe}\textbf{+}}\;{\color{amberdk}#1}}

\title{Learned Hindsight Credit Assignment \\ for Long-Horizon LLM Agents}

\newcommand{\affNYU}{\nu}
\newcommand{\affAWS}{\alpha}
\author{\begin{tabular}{@{}l@{}}
Varun Yerram$^{\,\affNYU}$\thanks{Work done during an internship at AWS AI Labs. Correspondence to: \texttt{y.varun@nyu.edu}} \quad
Gaurav Gupta$^{\,\affAWS}$ \quad Jerry Kong$^{\,\affAWS}$ \quad Abhijeet Awasthi$^{\,\affAWS}$\\[2pt]
Luke Huan$^{\,\affAWS}$ \quad Narayanan Sadagopan$^{\,\affAWS}$\\[4pt]
\normalfont $^{\affNYU}\,$New York University \qquad $^{\affAWS}\,$AWS AI Labs
\end{tabular}}

\iclrfinalcopy 
\begin{document}

\maketitle
\lhead{\emph{Preprint}}


\begin{abstract}


Sparse outcome rewards make it hard to tell which actions actually mattered, and training on them directly risks treating pivotal actions and irrelevant ones alike. Existing work has approached this issue through both prospective credit estimation and hindsight prompting. We take a complementary approach: instead of prompting for feedback, we explicitly learn it. We ask: Given the outcome and the state, how likely was the action that was taken? Comparing this to current policy likelihood provides a fine-grained attribution of each action to the realized future, letting us amplify or suppress its share of reward accordingly. We train a lightweight parameter-efficient estimator of this hindsight conditional, avoiding repeated prompting and reliance on instruction following. We integrate the resulting action-level attribution into the GRPO policy-gradient objective to construct our method, Learned Hindsight Credit Assignment (LHCA). Across ALFWorld, Sokoban and BabyAI with 1.5B, 3B and 7B models, LHCA beats outcome-based GRPO in over 80\% of pairwise seed comparisons, foresight methods in 88\% or more, and prompted hindsight in about 70\%. Combining LHCA with a state-matching-based approach attains the best mean success in every ALFWorld and Sokoban setting at 3B and 7B, showing that the two signals are complementary and highlighting the value of explicitly learning hindsight attribution\footnote{Code: \url{https://github.com/Varun221/lhca_research}}.

\end{abstract}

\etocdepthtag.toc{mainbody}
\vspace{-1em}\section{Introduction}

Long-horizon language-model agents increasingly solve tasks by interacting with external environments over many turns: searching for information, invoking tools, interpreting observations, and revising their plans before producing a final answer. Reinforcement learning (RL) provides a natural way to optimize this behavior from task outcomes, but the feedback available for training is often extremely sparse. An agent may take dozens of actions before receiving a single terminal reward indicating whether the task was completed successfully. This creates a fundamental credit-assignment problem: \textbf{which of the many actions along the trajectory actually drove the final outcome?}

Value-free methods such as Group Relative Policy Optimization \citep[GRPO;][]{shao2024deepseekmath} offer a particularly attractive training paradigm for LLMs. Rather than learning a separate value network, GRPO compares the terminal rewards of multiple trajectories sampled for the same query and uses their relative performance as the learning signal. This avoids the memory and estimation costs of a learned critic, but provides only coarse credit assignment: the same trajectory-level advantage is broadcast to every action. Consequently, a pivotal decision that determines task success receives the same credit as an incidental action whose effect on the outcome is negligible.

A growing body of work addresses this limitation by exploiting the information available after an interaction has unfolded. Retrospective methods use environmental feedback or completed trajectories to identify critical decisions, generate intermediate supervision, or refine step-level values~\citep{Chen2026RetrospectiveIL, Xu2026TRIAGERC, Yeo2026HINTSDTH, tan2026hcapo}. These results establish hindsight as a powerful source of information for long-horizon agents. However, besides counterfactual rollouts, causal models, and distance-based methods, a common way of obtaining this signal is to prompt an LLM to reason about the completed trajectory: the model is prompted to reflect on its behavior, generate feedback, or judge which earlier decisions were responsible for the outcome. Credit assignment is therefore mediated by an auxiliary instruction-following task rather than estimated directly from the trajectory distribution.

We revisit a probabilistic alternative through Hindsight Credit Assignment \citep[HCA;][]{harutyunyan2019hindsight}. HCA defines a hindsight distribution
$
h(a_t\mid s_t,f(\tau_{>t})),
$
which asks how likely an action becomes after observing a statistic of its realized future. Comparing this posterior with the action's probability under the policy,
$ \rho_t = \frac{h(a_t\mid s_t,f(\tau_{>t}))}
{\pi_\theta(a_t\mid s_t)},
$
has a precise interpretation: by Bayes' rule, $\rho_t$ measures how much taking the action changes the likelihood of the observed future. When the future makes an action substantially more likely, $\rho_{t}>1$; when the future is un-informative about the action, $\rho_t\approx1$. Hindsight can, therefore, provide fine-grained, value-free credit without requiring a separately learned critic.

Applying this approach to LLM agents poses two problems. First, estimating hindsight advantage exactly at each each action (Prop \ref{prop:hindsight-value}) involves multiple rollouts at each turn. We use an efficient strategy that involves only one forward pass each trajectory and show that it follows the same policy gradient upto a bounded second order term (Prop \ref{prop:sampled-bias-main}). Second, the rollout policy naturally provides $\pi_\theta(a_t\mid s_t)$, since actions are generated auto-regressively from their past. The hindsight distribution instead requires evaluating the same action conditioned on both its preceding context and information that occurs after it in the original trajectory. Under the trajectory’s natural ordering, however, a decoder-only policy cannot condition an action on this future information.

Our key observation is that \textbf{hindsight attribution can be formulated directly as a conditional sequence-likelihood estimation problem}. During training, the complete trajectory is already observed: the past \(s_t\), action \(a_t\), and future statistic \(f(\tau_{>t})\) are available. Rather than prompting an LLM to generate a retrospective judgment about the action, we directly estimate the likelihood of \(a_t\) conditioned on both \(s_t\) and \(f(\tau_{>t})\). We implement this using a lightweight LoRA adapter, placing the future statistic before\footnote{We explore a bidirectional variant which retains the natural sequence order, $s_t, a_t, f(\tau_{>t})$ in Appendix \ref{app:lhca-bidi}} the state and action so that a standard decoder-only model can condition on all required information when scoring the action. This turns hindsight attribution into a sequence-likelihood estimation problem. A single additional forward pass produces the posterior likelihood needed for action-level credit assignment, without auxiliary feedback generation or reliance on the policy's ability to follow a hindsight prompt.

Building on this estimator, we introduce Learned Hindsight Credit Assignment (LHCA), which brings the HCA construction into value-free group policy optimization. LHCA replaces GRPO's trajectory-level value estimate with a hindsight-weighted, turn-specific estimate before applying the same group-relative standardization and policy optimization machinery. This retains GRPO's efficient value-free training while allowing different actions within the same trajectory to receive different credit according to how strongly they are associated with the realized future. When the future is uninformative, the hindsight ratio approaches one and the resulting update recovers the GRPO signal; informative futures introduce a turn-specific correction that redistributes credit toward consequential decisions.

\begin{mainbox}
\begin{itemize}
\item We formulate turn-level credit assignment for long-horizon LLM agents inspired by the probabilistic hindsight distribution of HCA and derive a value-free, efficient hindsight-weighted estimator of state-action values compatible with group-relative policy optimization.
\item We introduce Learned Hindsight Credit Assignment (LHCA), which learns the hindsight conditional directly using a lightweight causal adapter by placing the observed future statistic before the state and action, avoiding auxiliary retrospective generation or hindsight instruction following.
\item We evaluate LHCA on long-horizon agentic tasks and compare it with existing outcome-level and retrospective credit-assignment approaches, together with ablations that isolate the effects of future conditioning, hindsight estimation, and empirical considerations in implementing a theoretical-derived estimator.
\end{itemize}
\end{mainbox}

\section{Methodology}
\begin{figure}[t]
\centering
\includegraphics[width=\linewidth]{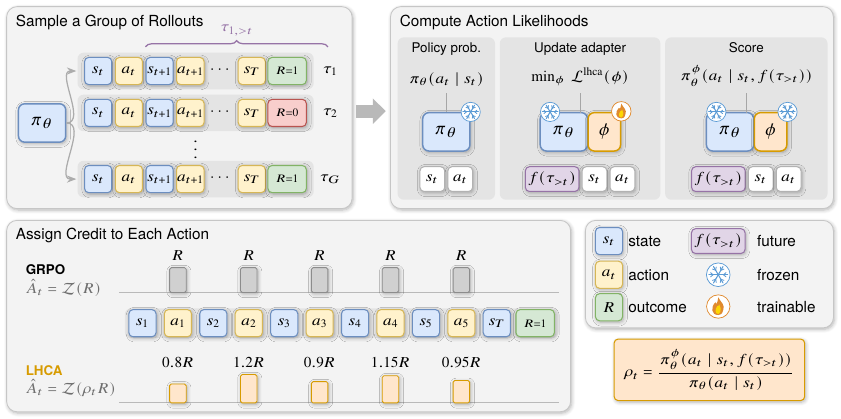}
\caption{\textbf{Overview of LHCA.} \textbf{Top left:} the policy $\pol$ samples a group of $G$ rollouts; $\tau_{1,>t}$ marks the future of rollout $\tau_1$ after turn $t$ (we drop the rollout index elsewhere). \textbf{Top right:} for every action, LHCA uses the generation probabilities $\pol(a_t \mid s_t)$, updates a lightweight LoRA adapter $\phi$ on top of the frozen policy to predict $a_t$ from $s_t$ and the future statistic $\fut{t}$ (See Eqn \ref{eq:biha-loss}), and finally scores the action with the resulting hindsight model $\pi^{\phi}_{\theta}$. \textbf{Bottom:} Outcome-based GRPO broadcasts the same outcome $R$ to every action, whereas LHCA reweights it by the hindsight ratio $\hratio_t$, so actions that the observed future supports receive more credit.}
\label{fig:overview}
\end{figure}

\subsection{Preliminaries and Notations}
\label{sec:prelim}

\paragraph{Turn-level MDP.} We formalize the long-horizon agentic task as a Markov Decision Process over interaction contexts. At turn $t$ we take the state to be the full interaction context $s_t = (o_0, a_0, \ldots, a_{t-1}, o_t)$, where each $o_i$ is an observation emitted by the environment (e.g., a webpage or tool output). The policy conditions on $s_t$ and produces an action $a_t = (y_{t,1}, \dots, y_{t,|a_t|})$ following $\pol(a_t \mid s_t)$. The environment emits an observation $o_{t+1}$, and the state updates as $s_{t+1} = (s_t, a_t, o_{t+1})$. The episode runs for $T$ turns yielding a trajectory: $\tau = (o_0, a_0, o_1, a_1, \ldots, o_T)$. These tasks are characterized by \emph{sparse} rewards, i.e., the environment provides a scalar outcome reward $R(\tau)$ only at termination ($t = T$), based on the completion status. The learning objective is:
\begin{equation}
  J(\pol) = \mathbb{E}_{\tau \sim \pol}\!\left[ R(\tau) \right].
  \label{eq:objective}
\end{equation}

\paragraph{Value-free group policy optimization.}
GRPO samples a group of $G$ trajectories $\{\tau_1, \ldots, \tau_G\}$ from the starting state for each input query following the current policy and uses group statistics as a baseline to compute the advantage:
\begin{equation}
  Q^{\mathrm{GRPO}}_i := R(\tau_i),
  \qquad A_i^{\mathrm{GRPO}} = \zscore\bigl( Q^{\mathrm{GRPO}}_i \bigr),
  \qquad \zscore(x_i) := \frac{x_i - \mu}{\sigma},
  \label{eq:grpo}
\end{equation}
where $Q^{\mathrm{GRPO}}_i = R(\tau_i)$ is GRPO's (implicit) per-trajectory value estimate, $\zscore(\cdot)$ denotes the group $z$-score (standardization), and $\mu, \sigma$ are the mean and standard deviation of the outcome rewards $\{R(\tau_i)\}_{i=1}^{G}$ within the group\footnote{The std. normalization can be removed as presented in Dr.\ GRPO \citep{Liu2025UnderstandingRT}, without affecting our comparison. We apply the same $z$-score to the GRPO and LHCA advantages.}. This reduces gradient variance through intra-group comparison without any additional value-network parameters. We write $\tau_{i,>t}$ for the suffix of rollout $\tau_i$ after turn $t$, and drop the trajectory index $i$ when it is clear from context.
GRPO and LHCA optimize $\pol$ with the same clipped policy-gradient surrogate, differing only in the advantage $\hat{A}_t$ assigned to each turn. 

For a sampled trajectory $\tau$ of $T$ turns,
\begin{equation}
\label{eq:grpo-objective}
\mathcal{J}(\theta) =
\mathbb{E}_{\substack{q \sim \mathcal{D} \\ \tau \sim \pi_{\theta_{\text{old}}}(\cdot \mid q)}}
\!\left[ \frac{1}{|a|} \sum_{t=1}^{T} \sum_{j=1}^{|a_t|}
\MC_{\eps}\!\big( r_{t,j}(\theta),\, \hat{A}_t \big) \right]
- \beta\, \KL\!\big(\pol \,\|\, \pi_{\text{ref}}\big),
\end{equation}
estimated over the $G$ trajectories sampled per query, where $\MC_{\eps}(r, A) := \min\!\big( r\,A,\; \clip(r,\, 1-\eps,\, 1+\eps)\, A \big)$ is the clipped surrogate term of PPO~\citep{schulman2017ppo} with clipping range $\eps$, $|a| = \sum_{t=1}^{T} |a_t|$ is the number of action tokens, $\pi_{\theta_{\text{old}}}$ and $\pi_{\text{ref}}$ are the previous-iteration and reference policies, $\hat{A}_t$ is the advantage of turn $t$ broadcast to its tokens, and $r_{t,j}(\theta) = \pi_\theta(y_{t,j}\mid s_t, y_{t,<j}) / \pi_{\theta_{\text{old}}}(y_{t,j}\mid s_t, y_{t,<j})$ is the token-level importance ratio.
Outcome-based GRPO sets $\hat{A}_t = A^{\mathrm{GRPO}}_i$, broadcasting a single trajectory-level scalar to every action token regardless of its contribution to the outcome.

\paragraph{Hindsight credit assignment.}
\label{sec:hindsight-intro}

Process reward models (PRMs) \citep{lightman2024verify, wang2024mathshepherd}, which are used both to guide generation at inference time and to supply rewards during RL training, ask the \emph{forward} question: from the current state, which action leads to a successful outcome? Such methods tend to have high-variance and difficult to train \citep{Suma2025DeepSeekR1IR, Zhang2025TheLO}. In this work, we ask the \emph{reverse} question: given that the outcome (or the full trajectory) was ultimately observed, how likely was this action? This formalizes the everyday intuition of \emph{hindsight}: once a sequence of events has played out, we can look back and identify the actions that were pivotal to the final outcome. Concretely, we build on the hindsight distribution introduced by \citet{harutyunyan2019hindsight},
\begin{equation}
  h\bigl(a_t \mid s_t, \fut{t}\bigr)
  \;:=\; \mathbb{P}_{\tau \sim \mathcal{T}^{\pol}(s_t)}\!\left( A_t = a_t \,\middle|\, \fut{t} \right),
  \label{eq:hindsight-dist}
\end{equation}
where $\mathcal{T}^{\pol}(s_t)$ is the distribution over trajectories that continue from $s_t$ under $\pol$. After unrolling a trajectory under the student policy $\pol(a_t \mid s_t)$, $h$ re-scores each action given a chosen statistic $\fut{t}$ of that action's future.

The credit signal is the \emph{hindsight attribution} $\hratio_t$, or the ratio between the two distributions:
\begin{equation}
  \begin{split}
    \hratio_t
    &= \frac{h\bigl(a_t \mid s_t, \fut{t}\bigr)}{\pol(a_t \mid s_t)}
     = \frac{\mathbb{P}\!\left(\fut{t} \mid A_t = a_t\right)}{\mathbb{P}\!\left(\fut{t}\right)},
  \end{split}
  \label{eq:ratio}
\end{equation}
where all probabilities are taken over $\tau \sim \mathcal{T}^{\pol}(s_t)$ and the second equality follows from a simple application of Bayes' rule. Intuitively, $\hratio_t > 1$ implies that knowing the future makes the action more likely than the policy judged it at decision-time or, equivalently, taking the action $a_t$ makes the observed future more likely than an average rollout. When $\hratio_t \approx 1$ the action is future-independent and when $\hratio_t < 1$ the future is evidence against the action. Consequently, we can use this term to amplify or suppress credit as it measures the \emph{consistency} with the observed future (through $f$). Note that, $\hratio_t$ does not label an action ``good'' or ``bad'' and the outcome reward still decides whether that future should be reinforced.

Under the sparse-reward setting of Section~\ref{sec:prelim}, hindsight attribution $\hratio_t$ recovers the exact state--action $Q$--value, as a degenerate case of the state-conditional Theorem~1 of \citet{harutyunyan2019hindsight} in which the future statistic determines the return.
\begin{proposition}[Hindsight $Q$-value identity]
\label{prop:hindsight-value}
Let $G_t = \gamma^{\,T-t} R(\tau)$ be the discounted return of a trajectory and a statistic $f$ such that $G_t$ is a deterministic function of $\fut{t}$. Then, for any state-action pair $s_t, a_t$ with $\pol(a_t \mid s_t) > 0$, the state--action value satisfies
\begin{equation}
  Q^{\pol}(s_t, a_t) \;:=\; \mathbb{E}_{\tau \sim \mathcal{T}^{\pol}(s_t, a_t)}\!\left[ G_t \right]
  \;=\; \mathbb{E}_{\tau \sim \mathcal{T}^{\pol}(s_t)}\!\left[ \hratio_t\, G_t \right],
  \label{eq:hindsight-q}
\end{equation}
where, $\hratio_t$ is the hindsight attribution in \eqref{eq:ratio}.
\end{proposition}
We provide the proof of Proposition~\ref{prop:hindsight-value} in Appendix~\ref{app:hindsight-proof}. Hindsight attribution allows crediting each action in proportion to how much it affects each sampled future trajectory.

\subsection{Efficient sampled-action estimate}

Proposition \ref{prop:hindsight-value} yields an unbiased estimate only when action to be scored, $a_t$ is chosen independently of the observed future. Using it directly therefore requires, at every turn, either additional rollouts from $s_t$ or additional candidate actions at $s_t$ scored against the observed future. Both multiply the cost per rollout, and the latter queries the hindsight parameters on (action, future) pairs outside its training distribution. To keep the required compute tractable, we instead score the sampled action against its own future, which only needs a single hindsight evaluation per turn, but makes the estimate biased. We characterize this bias as follows.

\begin{proposition}[Sampled-action hindsight estimate]
\label{prop:sampled-bias-main}
Assume the conditions of Proposition~\ref{prop:hindsight-value}, $|G_t| \le
G_{\max}$, and that $\hratio_t$ is computed from the exact hindsight
distribution $h$. Let $A_t \sim \pol(\cdot \mid s_t)$, let $F = f(T_{>t})$ be
the future of the same rollout, and define the sampled-action estimate
$\widehat{Q}_t := \hratio(A_t, F)\, G_t$. Let $V(s_t) := \mathbb{E}_{\tau \sim
\mathcal{T}^{\pol}(s_t)}[G_t]$ and $Q := Q^{\pol}$. Then, for every $a_t$
with $\pol(a_t \mid s_t) > 0$:
\begin{enumerate}
\item[(i)] \textbf{Target.} $\widetilde{Q}(s_t, a_t) :=
\mathbb{E}\big[\widehat{Q}_t \mid A_t = a_t\big] = \mathbb{E}_{\tau \sim
\mathcal{T}^{\pol}(s_t)}\big[\hratio_t^{\,2}\, G_t\big]$.
\item[(ii)] \textbf{Bias.} $\widetilde{Q}(s_t, a_t) - V(s_t) =
2\,\big(Q(s_t, a_t) - V(s_t)\big) + r(s_t, a_t)$, where
$r(s_t,a_t) := \mathbb{E}_{\tau \sim \mathcal{T}^{\pol}(s_t)}\big[(\hratio_t
- 1)^2\, G_t\big]$ satisfies
$|r(s_t,a_t)| \le G_{\max}\, \chi^2\big(\mathbb{P}(F \mid A_t =
a_t)\,\big\|\,\mathbb{P}(F)\big)$.
\item[(iii)] \textbf{Gradient.} $\mathbb{E}_{A_t \sim
\pol}\big[\nabla_\theta \log \pol(A_t \mid s_t)\, \widehat{Q}_t\big] = 2
\sum_{a} \nabla_\theta \pol(a \mid s_t)\, Q(s_t, a) + \sum_{a} \nabla_\theta
\pol(a \mid s_t)\, r(s_t, a)$.
\end{enumerate}
\end{proposition}

Proposition~\ref{prop:sampled-bias-main} shows that our efficient biased estimator is twice the policy gradient up to a bounded second-order term in $\rho - 1$. We defer more details and the proof to Appendix (\ref{app:sampled-bias}).
We form advantages, similar to GRPO, by $z$-score normalization of the per-action estimates $\widehat{Q}_{i,t}$ within each group as elaborated in Section~\ref{sec:hindsight-est}. Although this proposition motivates our core hindsight estimation procedure, practical estimation requires additional empirical considerations for training stability as we outline below.

\subsection{Learned Hindsight Credit Assignment}
\label{sec:hindsight-est}

Several prior works estimate some notion of hindsight to perform credit assignment. \citet{Chen2026RetrospectiveIL, Yeo2026HINTSDTH, Xu2026TRIAGERC} prompt an LLM to generate feedback and identify the pivotal actions in a trajectory. To avoid autoregressive generation at training time, \citet{tan2026hcapo} instead inject a trajectory summary into the existing policy and score the current action in a single forward pass. This is cheaper, but still leans on the instruction-following ability of the policy, since the \emph{trajectory-feedback prompt} can be out of distribution for the model being RL-trained. Concurrent work likewise prompts a feedback-conditioned policy for distillation or credit~\citep{hubotter2026sdpo, li2026serl, ma2026factor, li2026oppo}. 


\vspace{-0.5em}
\paragraph{Future Conditioning.} Notice that $h(a_t \mid s_t, \fut{t})$ is the likelihood of the action tokens $a_t$ under a model that can attend to the future statistic $\fut{t}$ in addition to the current state $s_t$. Therefore, our intuition is to turn the `hindsight estimation into a sequence-likelihood problem' rather than an instruction-following one. The state $s_t$ and the future statistic $\fut{t}$ are both fully observed context, whereas the current action $a_t$ is the token sequence for which we generate likelihood score. This hindsight likelihood $h$ can be estimated with an auto-regressive approach by simply ordering $\fut{t}$ before $s_t$ and $a_t$. Since $\pol(a_t \mid s_t)$ is already available from the rollout generation phase, computing the hindsight attribution $\hratio_t = h / \pol$ only requires one additional forward pass per action, which is fully parallelizeable across the trajectory. We can then use this ratio to assign credit to each turn in the trajectory, which we term Learned Hindsight Credit Assignment (LHCA). The choice of $\fut{t}$ depends on the task as different environments provide observations with varying structure. We ablate on the choice of $\fut{t}$ in Section~\ref{sec:results}

\paragraph{Hindsight Adapter Training.}
We train the adapter $\phi$ with an action-modeling objective on the sampled trajectories. For a trajectory $\tau$ with $T$ number of turns,
\begin{equation}
  \mathcal{L}^{\text{lhca}}(\phi, \tau)
  = - \sum_{t=1}^{T} \sum_{j=1}^{|a_t|} \log \pi^{\phi}_{\theta}\bigl(y_{t,j} \mid s_t,\, y_{t,<j},\, \fut{t}\bigr),
  \label{eq:biha-loss}
\end{equation}
where \(\pi^\phi_\theta(y_{t,j}\mid s_t,y_{t,<j},f(\tau_{>t}))\) is the likelihood the causal hindsight model assigns to the action token \(y_{t,j}\), using the frozen base policy \(\pi_\theta\) together with the trainable LoRA~\citep{hu2022lora} adapter \(\phi\). We prepend \(f(\tau_{>t})\) to the causal context, followed by \(s_t\) and the preceding action tokens \(y_{t,<j}\), so that the model can condition on the observed future while retaining the standard decoder-only attention structure.
Since trajectories are sampled from the frozen base policy, the adapter need not learn any new task knowledge, instead, it only teaches the model to attend to the future tokens via $\fut{t}$. Consequently, we keep it lightweight. We warm up $\phi$ on rollouts from the initial policy before training begins, and during training refresh it with the sampled rollouts per training-step to track policy drift. The loss is akin to infilling the action conditioned on the state and future statistic.

\vspace{-0.5em}
\paragraph{From scores to advantages.}
Because $h \approx \pi^{\phi}_{\theta}$ by construction, we estimate the hindsight ratio token by token, comparing the
adapted model with the rollout policy, and combine the token ratios into a length-normalized ratio over the tokens of $a_t$,
\begin{equation}
\hratio_{i,t,j}
  = \frac{\pi^{\phi}_{\theta}\bigl(y_{t,j} \mid y_{t,<j},\, s_{t},\, \fut{t}\bigr)}
         {\pi_{\theta}\bigl(y_{t,j} \mid y_{t,<j},\, s_{t}\bigr)}, \qquad
    \hratio_{i,t}
  = \Bigl( \prod_{j=1}^{|a_t|} \hratio_{i,t,j} \Bigr)^{1/(T_{\text{temp}}|a_t|)}
  \label{eq:rho-est}
\end{equation}
where $i$ indexes the trajectory in the group, $t$ the turn and $j$ the token of $a_t$ ($i$ is dropped on the right-hand side), $|a_t|$ is the number of tokens of $a_t$, and $T_{\text{temp}}$ controls the estimation noise; $T_{\text{temp}} > 1$ pulls the ratio toward 1. Length normalization takes the geometric mean of the token-level ratios, which puts actions of different lengths on the same scale, as is standard for sequence-level importance ratios \citep{zheng2025gspo}. In log space, this is the mean per-token log-ratio,
\begin{equation}
  \log \hratio_{i,t}
  =  \frac{1}{T_{\text{temp}}\, |a_t|} \sum_{j=1}^{|a_t|} \Bigl(\log \pi^{\phi}_{\theta}(y_{t,j} \mid y_{t,<j}, s_t, \fut{t}) - \log \pi_{\theta}(y_{t,j} \mid y_{t,<j}, s_t)\Bigr)
  \label{eq:rho-log}
\end{equation}
where $\theta$ is the rollout policy, so $\pi_{\theta}(y_{t,j} \mid y_{t,<j},\; s_t)$ is already available from generation phase.

Following Proposition~\ref{prop:sampled-bias-main}, we form the single-sample hindsight $Q$-estimate and standardize it into an advantage with the same group $z$-score used for GRPO in \eqref{eq:grpo}. The only change from GRPO is the value estimate fed into this standardization:
\begin{eqbox}
\begin{equation}
\begin{aligned}
  \text{GRPO:} \quad & Q^{\mathrm{GRPO}}_i = R(\tau_i), & A^{\mathrm{GRPO}}_i &= \zscore\bigl( Q^{\mathrm{GRPO}}_i \bigr), \\[2pt]
  \text{LHCA:} \quad & \widehat{Q}^{H}_{i,t} = \hlbox{\hratio_{i,t}\, \gamma^{\,T-t}}\, R(\tau_i), & A^{\text{HA-GRPO}}_{i,t} &= \zscore\bigl( \widehat{Q}^{H}_{i,t} \bigr).
\end{aligned}
  \label{eq:ha-grpo-adv}
\end{equation}
\end{eqbox}
LHCA then plugs its per-turn advantage into the same objective~\eqref{eq:grpo-objective}, setting $\hat{A}_t = A^{\text{HA-GRPO}}_{i,t}$ in place of GRPO's broadcast $\hat{A}_t = A^{\mathrm{GRPO}}_i$.

\paragraph{Empirical considerations.}
While the estimator above is principled, we found that some adjustments were helpful to improve training and validation metrics. First, we normalize the raw attribution $\hratio_{i,t}$ by its trajectory mean and clip the result to $[C_{\min}, C_{\max}]$,
\begin{equation}
  \hratio'_{i,t} = \clip\!\left( \frac{\hratio_{i,t}}{\frac{1}{T}\sum_{k}\hratio_{i,k}},\; C_{\min},\, C_{\max} \right).
  \label{eq:rho-new}
\end{equation}
We hypothesize that this trajectory normalization (i) reshuffles credit within a trajectory in a zero-sum manner, leaving the trajectory's net push to GRPO while hindsight arranges credit across the turns, and/or (ii) debiases a trajectory-level offset in the adapter's likelihood estimates; the normalized $\hratio'_{i,t}$ is mean-one across each trajectory and rollout group. We see that clipping is rarely activated ($<0.1\%$), which implies its only a protection for degenerate cases. We also apply a \emph{do-no-harm} mask that keeps advantages non-negative on successful trajectories, so hindsight only redistributes credit among their turns rather than flipping the sign of an action that led to a correct outcome. We ablate how much do these adjustments help in practice in Section \ref{sec:exp}.


Algorithm~\ref{alg:lhca} presents the LHCA update. Additional training details and hyperparameters are deferred to Appendix \ref{app:training-details}.

\begin{algorithm}[t]
\caption{GRPO + {\color{amberdk}LHCA}}
\label{alg:lhca}
\begin{algorithmic}[1]
\Require policy $\pi_\theta$; task prompts $\mathcal{D}$; {\color{amberdk}LoRA adapter $\phi$}
\State \algadd{Warm up $\phi$ on rollouts from $\pi_\theta$ via Eq.~(\ref{eq:biha-loss})}
\For{step $= 1, \dots, M$}
  \State Roll out $G$ trajectories $\{\tau_i\}_{i=1}^{G}$ per prompt with $\pi_\theta$; compute rewards $R(\tau_i)$
  \State \algadd{Refresh $\phi$ on $\{\tau_i\}_{i=1}^{G}$ via Eq.~(\ref{eq:biha-loss})}
  \State \algadd{Score hindsight ratios $\hratio_{i,t}$ with $\pi_\theta^\phi$ via Eq.~(\ref{eq:rho-est})}
  \State \algadd{Normalize by the trajectory mean and clip: $\hratio'_{i,t}$ via Eq.~(\ref{eq:rho-new})}
  \State \algadd{$A^{\text{HA-GRPO}}_{i,t} = \zscore(\hratio'_{i,t}\,\gamma^{\,T-t} R(\tau_i))$} \Comment{GRPO: $\zscore(R(\tau_i))$}
  \State \algadd{Do-no-harm: $A^{\text{HA-GRPO}}_{i,t} \gets \max\{A^{\text{HA-GRPO}}_{i,t}, 0\}$ if $\tau_i$ succeeds}
  \State \algadd{$\hat{A}_{i,t} = A^{\mathrm{GRPO}}_i + \omega\, A^{\text{HA-GRPO}}_{i,t}$} \Comment{macro + micro}
  \State Update $\pi_\theta$ by maximizing Eq.~(\ref{eq:grpo-objective}) with $\hat{A}_t = \hat{A}_{i,t}$
\EndFor
\Ensure $\pi_\theta$
\end{algorithmic}
\end{algorithm}

\paragraph{Connection to vanilla GRPO.}

We can connect hindsight-based advantage  to GRPO's by splitting the hindsight ratio into a unit term and a deviation, $\hratio_{i,t} = 1 + \delta_{i,t}$.

\begin{proposition}[GRPO+LHCA decomposition]
\label{prop:grpo-decomp}
Taking $\gamma = 1$ and standardizing the advantages over the same $NT$-token group. With $\delta_{i,t} := \hratio_{i,t} - 1$, the LHCA advantage decomposes as
\begin{equation}
  A^{\text{HA-GRPO}}_{i,t}
  = \frac{\sigma_R}{\sigma_{R + \delta R}}\, A^{\text{GRPO}}_{i,t}
  \;+\; \frac{\sigma_{\delta R}}{\sigma_{R + \delta R}}\, \zscore\;\!\bigl(\delta_{i,t} R(\tau_i)\bigr),
  \label{eq:grpo-decomp}
\end{equation}
where $\sigma_R$, $\sigma_{\delta R}$, and $\sigma_{R + \delta R}$ are the group standard deviations of $R(\tau_i)$, $\delta_{i,t} R(\tau_i)$, and their sum. In particular, if $\delta_{i,t} \approx 0$ for every action then $A^{\text{HA-GRPO}}_{i,t} \approx A^{\text{GRPO}}_{i,t}$.
\end{proposition}

The hindsight advantage is thus a positive multiple of the GRPO advantage plus a $z$-scored hindsight correction, each weighted by the fraction of the total spread it carries; it recovers GRPO exactly when the future is uninformative ($\rho=1$). Interestingly, the hindsight term enters in proportion to its own dispersion $\sigma_{\delta R}$, so a hindsight signal that barely varies and carries little information is automatically down-weighted without any tuned mixing coefficient. We defer proof to Appendix~\ref{app:grpo-decomp-proof}. Following prior works~\citep{feng2025group, tan2026hcapo} we consider $A^{\text{HA-GRPO}}_{i,t}$ as the \textit{micro} signal and $A^{\text{GRPO}}_{i}$ as the pure \textit{macro} signal. We use a combination of both which protects training from noisy estimation of hindsight signal. We show an ablation without the macro term in Section~\ref{sec:results}.

\section{Experiments and Results}
\label{sec:exp}

\subsection{Experimental Setup}

\begin{table}[!t]
\small
\centering
\caption{Success rate (\%) on ALFWorld (unseen tasks) and Sokoban with Qwen2.5-1.5B/3B/7B-Instruct. Mean over 5 training seeds; subscripts give the 95\% confidence-interval half-width ($t$-interval). HCAPO and LHCA are reported with both future statistics $\fut{t} \in \{o_T, \tau_{>t}\}$. \textbf{Bold} and \underline{underline} denote best and second best mean in each column respectively.}
\label{tab:main-results}
\setlength{\tabcolsep}{3pt}
\renewcommand{\arraystretch}{1.05}
\begin{tabular}{l ccc ccc}
\toprule
& \multicolumn{3}{c}{ALFWorld} & \multicolumn{3}{c}{Sokoban} \\
\cmidrule(lr){2-4} \cmidrule(lr){5-7}
Method & 1.5B & 3B & 7B & 1.5B & 3B & 7B \\
\midrule
GRPO & $66.5_{\pm 7.9}$ & $73.1_{\pm 4.1}$ & $80.1_{\pm 4.8}$ & $41.2_{\pm 3.7}$ & $33.8_{\pm 18.2}$ & $55.9_{\pm 21.6}$ \\
PRIME & $26.1_{\pm 12.2}$ & $46.3_{\pm 1.5}$ & $65.1_{\pm 11.2}$ & $26.0_{\pm 14.4}$ & $38.9_{\pm 7.9}$ & $44.6_{\pm 23.9}$ \\
iStar & $1.8_{\pm 3.3}$ & $26.3_{\pm 8.3}$ & $38.1_{\pm 11.2}$ & $29.1_{\pm 3.4}$ & $28.8_{\pm 15.1}$ & $33.6_{\pm 11.4}$ \\
GiGPO & $84.0_{\pm 9.5}$ & $86.9_{\pm 3.8}$ & $83.9_{\pm 11.2}$ & $43.0_{\pm 4.4}$ & $44.0_{\pm 5.4}$ & $57.2_{\pm 26.2}$ \\
HCAPO ($o_T$) & $\mathbf{88.0}_{\pm 4.0}$ & $84.6_{\pm 2.2}$ & $84.6_{\pm 4.4}$ & $\underline{45.1}_{\pm 6.9}$ & $38.9_{\pm 6.6}$ & $32.3_{\pm 21.8}$ \\
HCAPO ($\tau_{>t}$) & $86.6_{\pm 4.7}$ & $87.2_{\pm 3.9}$ & $87.2_{\pm 4.5}$ & $42.1_{\pm 5.5}$ & $41.8_{\pm 4.1}$ & $38.5_{\pm 13.6}$ \\
\midrule
LHCA ($o_T$) & $87.0_{\pm 7.3}$ & $84.3_{\pm 1.9}$ & $87.6_{\pm 3.6}$ & $42.7_{\pm 8.8}$ & $46.1_{\pm 5.6}$ & $52.7_{\pm 14.4}$ \\
LHCA ($\tau_{>t}$) & $86.9_{\pm 4.6}$ & $85.8_{\pm 4.1}$ & $87.9_{\pm 2.4}$ & $\mathbf{47.8}_{\pm 9.0}$ & $45.0_{\pm 13.3}$ & $50.0_{\pm 8.3}$ \\
\midrule
GiGPO+LHCA ($o_T$) & $84.3_{\pm 4.0}$ & $\mathbf{91.8}_{\pm 1.8}$ & $\underline{88.8}_{\pm 4.5}$ & $44.5_{\pm 5.3}$ & $\underline{46.7}_{\pm 9.4}$ & $\mathbf{63.5}_{\pm 8.8}$ \\
GiGPO+LHCA ($\tau_{>t}$) & $\underline{87.6}_{\pm 3.4}$ & $\underline{88.8}_{\pm 3.1}$ & $\mathbf{90.6}_{\pm 2.2}$ & $42.7_{\pm 6.1}$ & $\mathbf{53.5}_{\pm 10.4}$ & $\underline{62.5}_{\pm 10.2}$ \\
\bottomrule
\end{tabular}

\vspace{0.8em}
\caption{BabyAI success rate (\%) with Qwen2.5-7B-Instruct; mean over 3 training seeds, subscripts show 95\% CI. \textbf{Bold} and \underline{underline} denote best and second best mean in each column respectively.}
\label{tab:babyai-results}
\renewcommand{\arraystretch}{1.1}
\begin{tabular}{l ccccccc}
\toprule
Method & GoTo & Unlock & Open & Boss & Pickup & Other & All \\
\midrule
Base & $54.5$ & $0.0$ & $0.0$ & $0.0$ & $30.0$ & $40.0$ & $22.0$ \\
GRPO & $\mathbf{78.2}_{\pm 12.0}$ & $\underline{3.0}_{\pm 5.2}$ & $34.7_{\pm 74.6}$ & $12.0_{\pm 9.9}$ & $28.3_{\pm 25.9}$ & $33.3_{\pm 25.9}$ & $34.3_{\pm 13.7}$ \\
PRIME & $71.5_{\pm 10.4}$ & $0.6_{\pm 2.6}$ & $0.0_{\pm 0.0}$ & $6.7_{\pm 5.7}$ & $36.7_{\pm 19.0}$ & $41.7_{\pm 25.9}$ & $28.5_{\pm 1.2}$ \\
iStar & $9.7_{\pm 41.7}$ & $0.0_{\pm 0.0}$ & $0.0_{\pm 0.0}$ & $2.7_{\pm 11.5}$ & $3.3_{\pm 14.3}$ & $3.3_{\pm 14.3}$ & $3.7_{\pm 15.7}$ \\
GiGPO & $70.3_{\pm 14.5}$ & $\underline{3.0}_{\pm 6.9}$ & $37.3_{\pm 80.3}$ & $\underline{13.3}_{\pm 15.2}$ & $\underline{40.0}_{\pm 21.5}$ & $41.7_{\pm 14.3}$ & $34.7_{\pm 17.6}$ \\
HCAPO ($o_T$) & $73.3_{\pm 2.6}$ & $\underline{3.0}_{\pm 6.9}$ & $48.0_{\pm 9.9}$ & $\underline{13.3}_{\pm 5.7}$ & $31.7_{\pm 7.2}$ & $36.7_{\pm 19.0}$ & $35.5_{\pm 5.0}$ \\
HCAPO ($\tau_{>t}$) & $72.7_{\pm 15.6}$ & $2.4_{\pm 10.4}$ & $30.7_{\pm 66.2}$ & $12.0_{\pm 9.9}$ & $35.0_{\pm 24.8}$ & $36.7_{\pm 7.2}$ & $33.2_{\pm 9.6}$ \\
\midrule
LHCA ($o_T$) & $\underline{77.6}_{\pm 5.2}$ & $\mathbf{3.6}_{\pm 12.0}$ & $\mathbf{57.3}_{\pm 5.7}$ & $\mathbf{17.3}_{\pm 11.5}$ & $\mathbf{43.3}_{\pm 7.2}$ & $\underline{43.3}_{\pm 7.2}$ & $\mathbf{40.3}_{\pm 4.7}$ \\
LHCA ($\tau_{>t}$) & $74.5_{\pm 0.0}$ & $\mathbf{3.6}_{\pm 9.0}$ & $\underline{56.0}_{\pm 9.9}$ & $\mathbf{17.3}_{\pm 5.7}$ & $38.3_{\pm 25.9}$ & $\mathbf{50.0}_{\pm 12.4}$ & $\underline{39.5}_{\pm 5.0}$ \\
\bottomrule
\end{tabular}

\vspace{0.8em}
\includegraphics[width=\linewidth]{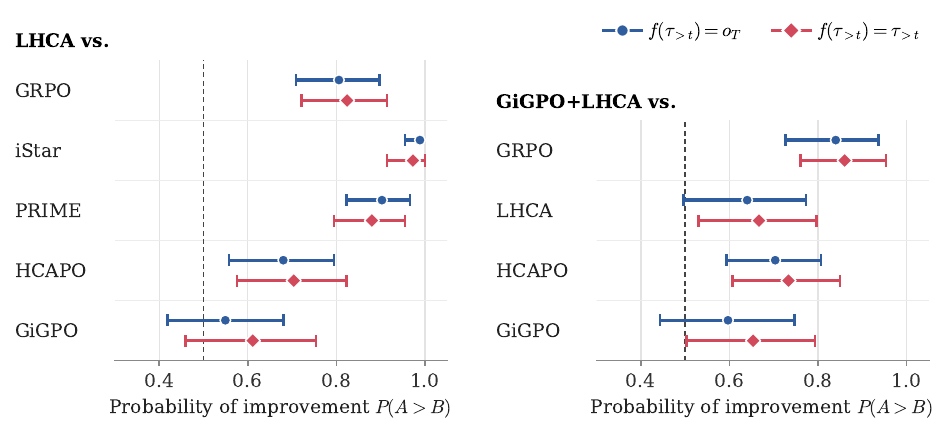}
\captionof{figure}{Aggregate probability of improvement $P(A > B)$ \citep{agarwal2021deep}, the probability that a randomly chosen training seed of method A outperforms a randomly chosen seed of method B, averaged over all settings above. Bars give 95\% stratified-bootstrap confidence intervals; comparisons against HCAPO and LHCA use the same future statistic $\fut{t}$. An interval entirely above $0.5$ (dashed line) means that A outperforms B in aggregate.}
\label{fig:prob-improvement}
\end{table}

 \paragraph{Datasets and Tasks.} We evaluate on three multi-turn agentic benchmarks commonly used in prior literature.
\textbf{ALFWorld} \citep{DBLP:conf/iclr/ShridharYCBTH21}  is designed to assess the ability of LLM agents to perform multi-step decision-making in an embodied environment. In each episode, the agent receives a text goal and has to accomplish it through multi-turn interaction with the environment. It includes 3,287 task instances across six categories of common household activities: Pick \& Place (Pick), Examine in Light (Look), Clean \& Place (Clean), Heat \& Place (Heat), Cool \& Place (Cool), and Pick Two \& Place (Pick2). \textbf{BabyAI} \citep{chevalier2019babyai, chevalier2023minigrid} is a 2D grid world in which the agent completes language conditioned navigation tasks. Here, each observation provides only the agent's relative position to the target locations, so the agent must track obstacles and its traversed path to solve the task effectively. We group the tasks into six categories: GoTo (plain navigation), Unlock (finding a key and unlocking a door), Open (opening a door), Boss (compositional "boss" level tasks), Pickup (locate and pickup specified object), and Other (FindRoom, AOD, SLoc). We also use \textbf{Sokoban} \citep{junghanns2001sokoban} where the agent faces a spatial planning task, pushing boxes to target positions in a grid world with a time penalty. The observation consists of the entire grid state. 
These environments capture different challenges of multi-step alignment and planning.

\paragraph{Models and Baselines.} We use Qwen2.5-1.5B/3B/7B-Instruct \citep{yang2024qwen25} for our experiments. Our initial experiments with Qwen3 \citep{yang2025qwen3technicalreport} showed that it produces highly verbose reasoning traces hitting the maximum response limit during thinking. It produces few valid actions at the start, resulting in initial steps spent only to reduce the response length. Consequently it works worse than Qwen2.5 at our settings (Appendix \ref{app:qwen3}). Allowing larger response lengths increases resource usage significantly, so we stick to Qwen2.5 in our experiments. We compare with GRPO \citep{shao2024deepseekmath} as the primary baseline. iStar \citep{liu2026agentic} uses a turn-level DPO-based approach to score each action by its likelihood of leading to success, which we use as a \emph{foresight} baseline. Among existing hindsight literature, we use HCAPO (prompting) \citep{tan2026hcapo} as representative of prompting based hindsight scoring. We further compare with GiGPO \citep{feng2025group}, which assigns step-level credit by grouping identical anchor states, and PRIME \citep{cui2025processreinforcementimplicitrewards}, the implicit process-reward method that iStar builds on, and evaluate the combination GiGPO+LHCA.

\paragraph{Training and Implementation details.} We use \texttt{verl-agent} \citep{feng2025group} codebase for ALFWorld and Sokoban environments and use \texttt{AgentGym} \citep{xi2024agentgym} for BabyAI simulations. All implementations use veRL \citep{sheng2024hybridflow} as the core engine. For ALFWorld we report results on the held out unseen tasks. For Sokoban, we report results on randomly generated 128x5 puzzles. For BabyAI, we report results on a held-out set of tasks. We setup our tasks to assign reward at the end of the episode (on Sokoban, the sum of step rewards), with episodes of upto 50, 15 and 20 turns the return has to be attributed to the right turns. Every method is trained with 5 training seeds (3 on BabyAI), and we report results after 150 steps of training. We provide more hyperparameters and training details in Appendix \ref{app:training-details}. LHCA trains an additional LoRA adapter at every step and adds one training and one inference forward pass per turn, which with an efficient implementation retains its step time within $6$--$19\%$ of HCAPO's step time as generation time dominates in multi-turn environments (Appendix~\ref{app:step-time}). We present our training curves in Appendix \ref{app:training-curves}.

\subsection{Results and Ablations}
\label{sec:results}


\paragraph{Main Results.}
Table~\ref{tab:main-results} reports results on ALFWorld and Sokoban at three model sizes, and Table~\ref{tab:babyai-results} on BabyAI with Qwen2.5-7B-Instruct. Even with five seeds per method, our results show overlapping confidence intervals due to high variance in RL training and evaluation setups. (Appendix~\ref{app:variance}).  For ascertaining statistical significance of improvements, we also report the aggregate probability of improvement $P(A > B)$ over all settings \citep{agarwal2021deep} (Figure~\ref{fig:prob-improvement}). LHCA significantly outperforms GRPO ($P = 0.81$ and $0.82$ with $o_T$ and $\tau_{>t}$) and the implicit process-reward baselines PRIME and iStar ($P = 0.88$--$0.99$), all with 95\% confidence intervals above $0.5$. iStar training collapses on ALFWorld at 1.5B (Appendix \ref{app:istar-instability}). With the same future statistic, LHCA outperforms prompted-hindsight (HCAPO) in aggregate over benchmarks and model sizes ($P = 0.68$ $[0.56, 0.79]$ with $o_T$ and $0.70$ $[0.58, 0.82]$ with $\tau_{>t}$). LHCA is competitive with GiGPO ($P = 0.55$ and $0.61$). As GiGPO uses a handcrafted feedback-based approach, we test whether LHCA learns a complementary signal by combining them. GiGPO+LHCA achieves best mean in every ALFWorld and Sokoban setting at 3B and 7B, outperforms LHCA and GiGPO ( $\fut{\tau_{>t}}$) in aggregate.


\vspace{-0.5em}\paragraph{The learned ratio carries credit.}
Table \ref{tab:component-ablation} presents leave-one-out ablations for each component of LHCA. Shuffling $\hratio$ across the turns of each trajectory keeps its values but assigns them to the wrong actions, and costs $6.8$ points on ALFWorld and $5.2$ on Sokoban on the mean. Removing it ($\hratio = 1$, i.e., GRPO with discounted turn-level advantages) costs $6.7$ points on Sokoban, where performance falls to the GRPO level.
Across all six environment-future settings, $\hratio = 1$ LHCA outperforms uniform credit signal ($P = 0.69$ $[0.54, 0.83]$; Appendix~\ref{app:rhoone}). We also verify that our hindsight signal does not degenerate to $1/\pi$ in Appendix \ref{app:rho-degeneration}.

\vspace{-0.5em}\paragraph{From theory to practice.}
The variant closest to Proposition \ref{prop:sampled-bias-main} (no macro term, no do-no-harm, $\gamma = 1$, no trajectory normalization, $T_{\text{temp}} = 1$) loses $17.2$ points on ALFWorld and $11.4$ on Sokoban. Turn-level discounting is essential ($\gamma = 1$: $-15.7$ and $-7.5$), the GRPO macro term stabilizes training on Sokoban ($-12.2$ without it), trajectory normalization removes trajectory-level offsets in $\hratio$ ($-3.0$ and $-5.8$), and do-no-harm is a small safeguard that prevents negative advantages in successful trajectories and gives a small boost.

\vspace{-0.5em}\paragraph{Ablating on $T_{\text{temp}}$.}
We ablate the downstream effect of the tempering temperature $T_{\text{temp}}$, which controls the spread of hindsight distribution and attribution used for training. Proposition \ref{prop:grpo-decomp} shows that a highly dispersed hindsight ratio suppresses the contribution of GRPO's advantage to the combined signal and hindsight estimates can be noisy for individual actions. Consequently, $T_{\text{temp}}$ ends up being an important hyperparameter in practice (Figure~\ref{fig:ttemp} in Appendix~\ref{app:ttemp}).

\begin{table}[t]
\small
\centering
\caption{Component ablations with Qwen2.5-1.5B-Instruct, success rate (\%). Median$\pm$MAD; LHCA and GRPO over 5 training seeds, each ablation over 3. $\Delta$ is the change from full LHCA. ALFWorld (unseen tasks) with $\fut{t} = o_T$, $T_{\text{temp}} = 5$; Sokoban with $\fut{t} = \tau_{>t}$, $T_{\text{temp}} = 3$. Combined ablations are written as letter sums; Theory-closest is M+H+G+N with $T_{\text{temp}} = 1$.}
\label{tab:component-ablation}
\setlength{\tabcolsep}{12pt}
\renewcommand{\arraystretch}{1.1}
\begin{tabular}{l c@{\hspace{4pt}}c c@{\hspace{4pt}}c}
\toprule
& \multicolumn{2}{c}{ALFWorld} & \multicolumn{2}{c}{Sokoban} \\
\cmidrule(lr){2-3} \cmidrule(lr){4-5}
Variant & Success Rate & $\Delta$ & Success Rate & $\Delta$ \\
\midrule
LHCA & $88.1_{\pm 2.9}$ &  & $49.4_{\pm 3.5}$ &  \\
\quad $\hratio=1$ & $87.3_{\pm 0.0}$ & \deltadown{0.8} & $42.7_{\pm 5.1}$ & \deltadown{6.7} \\
\quad Shuffled $\hratio$ & $81.3_{\pm 2.9}$ & \deltadown{6.8} & $44.2_{\pm 1.9}$ & \deltadown{5.2} \\
\quad No macro (M) & $88.8_{\pm 3.0}$ & \deltaup{0.7} & $37.2_{\pm 1.9}$ & \deltadown{12.2} \\
\quad No do-no-harm (H) & $86.6_{\pm 1.5}$ & \deltadown{1.5} & $48.0_{\pm 0.4}$ & \deltadown{1.4} \\
\quad $\gamma=1$ (G) & $72.4_{\pm 0.0}$ & \deltadown{15.7} & $41.9_{\pm 0.6}$ & \deltadown{7.5} \\
\quad No traj.-norm (N) & $85.1_{\pm 3.7}$ & \deltadown{3.0} & $43.6_{\pm 1.9}$ & \deltadown{5.8} \\
\quad M+H+G & $65.7_{\pm 2.2}$ & \deltadown{22.4} & $30.9_{\pm 0.1}$ & \deltadown{18.5} \\
\quad M+H+G+N & $67.9_{\pm 5.2}$ & \deltadown{20.2} & $44.1_{\pm 2.0}$ & \deltadown{5.3} \\
\quad Theory-closest & $70.9_{\pm 1.5}$ & \deltadown{17.2} & $38.0_{\pm 0.3}$ & \deltadown{11.4} \\
\midrule
GRPO & $64.9_{\pm 5.2}$ & \deltadown{23.2} & $41.4_{\pm 2.3}$ & \deltadown{8.0} \\
\bottomrule
\end{tabular}
\end{table}

\begin{figure}[h]
\centering
\includegraphics[width=\linewidth]{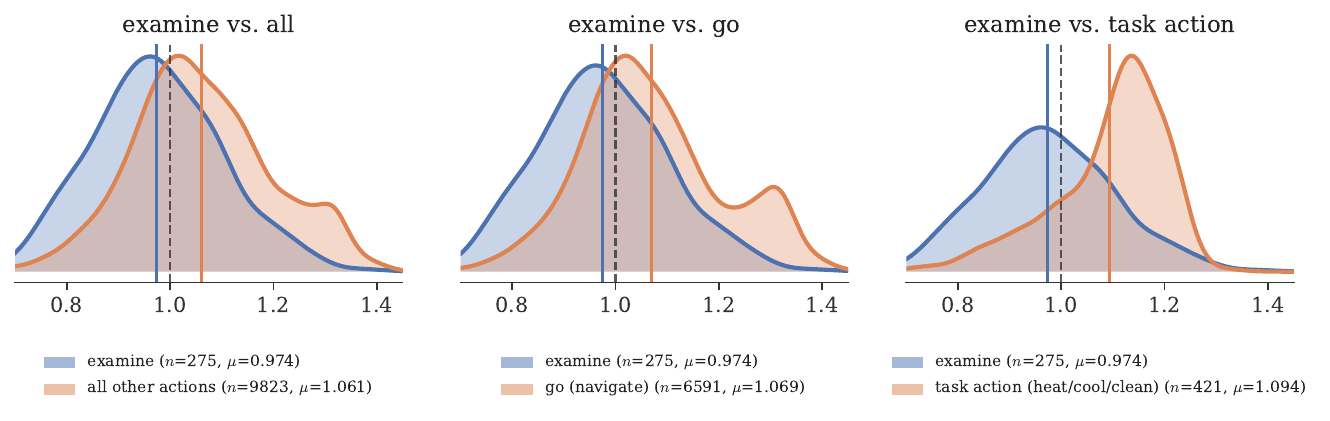}
\caption{Hindsight ratio $\rho$ separates actions by their relevance to the outcome. \texttt{examine} (pure inspection, \colorswatch{examinecolor}, $n{=}275$, mean $0.974$) receives lower credit than all other actions, and the separation grows as the comparison group becomes more consequential to the episode's outcome. The dashed line marks $\rho=1$; solid lines mark each distribution's mean. Left to right, the comparison group becomes more consequential to the outcome and the separation between the two distributions grows accordingly ($+0.087, +0.095, +0.120$)}
\label{fig:rho-dist-alfworld}
\end{figure}

\vspace{-0.5em}\paragraph{Hindsight ratio analysis.}
To test whether the learned hindsight ratio $\hratio$ corresponds to intuitively important actions, we examine its distribution over actions taken by a trained \textit{ALFWorld} policy (Qwen2.5-1.5B-Instruct). We analyze the action corresponding to \texttt{examine} (pure inspection, which does not change the environment) and compare its $\hratio$ distribution against (a) all other actions, (b) navigation (\texttt{go}), and (c) the task-defining transformations (\texttt{heat}/\texttt{cool}/\texttt{clean}). The idea is to see whether the learned hindsight ratio $\hratio = h/\pi$ assigns credit sensibly, and whether it separates actions by their relevance to the outcome. Intuitively \texttt{examine} does not change the environment and should receive lower credit than other actions, and this should be reflected in its $\hratio$ distribution. The distributions in Figure \ref{fig:rho-dist-alfworld} separate cleanly and in the expected direction: \texttt{examine} sits below $\hratio=1$ (mean $0.974$) while every comparison group sits above it, and the separation grows from $+0.087$ (vs.\ all other actions) to $+0.120$ (vs.\ task actions) as the comparison group becomes more consequential to the episode's outcome.

\section{Related Work}
\label{sec:related-work}

\paragraph{Credit assignment for LLM agents.} RL is widely used to train LLM agents for multi-turn interactive tasks \citep{feng2025group, jin2025searchr}, and as horizons grow, credit assignment becomes a bottleneck. Value-free group methods such as GRPO \citep{shao2024deepseekmath} broadcast one trajectory-level advantage to every action. GiGPO \citep{feng2025group} adds step-level advantages by grouping identical anchor states across trajectories, and turn-level policy-gradient methods such as Turn-PPO \citep{li2026turnppoturnleveladvantageestimation} and SORL \citep{li2026stabilizingoffpolicytraininglonghorizon} recast the interaction as a turn-level MDP. Foresight methods estimate how likely each action is to lead to success: value-based turn PRMs such as AgentPRM \citep{xi2025agentprmprocessrewardmodels} and SWEET-RL \citep{zhou2025sweetrltrainingmultiturnllm} learn a turn-level value function, implicit PRMs such as PRIME \citep{cui2025processreinforcementimplicitrewards} and iStar \citep{liu2026agentic} derive per-step rewards from a separately trained full-size model, and information-gain or potential-based methods \citep{wang2026informationgainbasedpolicyoptimization, liu2026picapivotbasedcreditassignment, xie2026tips} add dense per-turn shaping.

\paragraph{Fine-grained credit for LLM reasoning.} For single-turn reasoning, VinePPO \citep{kazemnejad2025vineppo} and OPPO \citep{li2026oppo} replace the learned critic of PPO \citep{schulman2017ppo} with Monte-Carlo or recursive value estimates, GRPO-$\lambda$ \citep{parthasarathi2025grpolambdacreditassignmentimproves} spreads the group-level advantage across tokens with $\lambda$-returns, and PURE \citep{cheng2025stop} aggregates step-level process rewards with a min-form rule. ITPO \citep{wang2026implicit} and $\Delta$Belief-RL \citep{auzina2026intrinsiccreditassignmentlong} read dense per-turn rewards from shifts in the model's own log-probabilities; LHCA also works with log-probabilities, but of a hindsight model conditioned on the realized future.

\paragraph{Hindsight-based credit assignment.} HCA \citep{harutyunyan2019hindsight} credits an action by how much the realized future changes its probability. For LLM agents, the hindsight signal is obtained by prompting the policy or a judge with the outcome \citep{tan2026hcapo, Chen2026RetrospectiveIL}, by distilling autoregressively generated hindsight feedback \citep{Yeo2026HINTSDTH}, from counterfactual rollouts, causal models, or privileged critics \citep{chen2026exacteasiercreditassignment, li2026counterfactualcreditpolicyoptimization, meng2026craftcounterfactualcreditassignment, zhang2025criticsearch}, or from distances between the policy and hindsight distributions \citep{jiang2026from}. Closest to our work, HCAPO \citep{tan2026hcapo} scores each action by prompting the training policy with a summary of the outcome and using only $h$ (App \ref{app:logh-vs-loghpi}) to reweight actions. LHCA instead learns the hindsight distribution directly with a lightweight LoRA adapter and compares it with the policy's own likelihood, computing credit from existing rollouts without additional rollouts, autoregressive feedback generation, or external supervision, at a modest overhead (Appendix~\ref{app:step-time}).

\section{Conclusions}

We introduced Learned Hindsight Credit Assignment (LHCA), a value-free approach for assigning fine-grained credit in long-horizon LLM agents with sparse outcome rewards. Building on the probabilistic formulation of hindsight credit assignment, LHCA asks how likely an observed action becomes after conditioning on its realized future and compares this hindsight likelihood with the action probability under the rollout policy. Rather than eliciting this signal through retrospective prompting, LHCA directly learns the hindsight conditional with a lightweight causal adapter, turning hindsight estimation into a sequence-likelihood problem. The resulting attribution provides turn-specific credit while retaining the group-relative optimization framework of GRPO.

Across ALFWorld, Sokoban, and BabyAI, LHCA generally improves over outcome-reward GRPO and outperforms prompting-based hindsight credit assignment, with particularly strong gains on Sokoban and BabyAI; it also outperforms implicit process-reward methods and is complementary to GiGPO. Our ablations further show that the learned hindsight ratio carries credit, and that the practical components are what make hindsight credit assignment trainable at LLM scale. Finally, analysis of the learned attribution shows that LHCA assigns systematically lower hindsight ratios to purely observational actions than to increasingly consequential actions, providing evidence that the learned signal captures meaningful differences in action relevance. Together, these results suggest that explicitly learning the probabilistic relationship between actions and their realized futures provides a practical route to finer-grained credit assignment without requiring a learned value function or retrospective generation.

\clearpage

\section*{Ethics Statement}
This work studies credit assignment for reinforcement-learning training of
language-model agents in simulated, publicly available environments
(ALFWorld, Sokoban, and BabyAI) using openly released models. It involves
no human subjects, personal data, or interaction with real-world systems.
More sample-efficient agent training lowers the cost of producing capable
autonomous agents, which could be deployed in settings where their actions
have real consequences. In addition, the learned hindsight ratio is a
statistical association between an action and its observed future, not a
causal explanation of agent behavior, and should not be interpreted as
one. We evaluate only task success in simulated environments and make no
claims about the safety-relevant behavior of the trained agents.


\bibliography{iclr2027_conference}
\bibliographystyle{iclr2027_conference}

\clearpage
\appendix

\etocdepthtag.toc{appendix}
\etocsettagdepth{mainbody}{none}
\etocsettagdepth{appendix}{subsection}
\etocsettocstyle{\section*{Appendix}}{}
\tableofcontents
\clearpage

\section{Proofs}
\label{app:proofs}

\subsection{Proof of Proposition~\ref{prop:hindsight-value}}
\label{app:hindsight-proof}

\begin{proof}
Throughout we write $Q$ for $Q^{\pol}$, and all probabilities and expectations
are taken over trajectories $\tau \sim \mathcal{T}^{\pol}(s_t)$ that continue from
$s_t$ under the policy
$\pol$. By construction, the policy is the marginal action distribution at $s_t$,
$\pol(a_t \mid s_t) = \mathbb{P}(A_t = a_t)$, and the hindsight distribution is the
posterior $h(a_t \mid s_t, \fut{t}) = \mathbb{P}(A_t = a_t \mid f(T_{>t}) = \fut{t})$,
where $T_{>t}$ is the random future suffix. Write $F = f(T_{>t})$ for the random
future statistic, and let $f'$ range over its support. By assumption, $G_t = g(F)$ for some deterministic function $g$.

By definition, $Q(s_t, a_t) = \mathbb{E}_{\tau \sim \mathcal{T}^{\pol}(s_t, a_t)}\!\left[ G_t \right]
= \mathbb{E}\!\left[ G_t \mid A_t = a_t \right]$, since conditioning a policy rollout
on $A_t = a_t$ yields exactly the action-conditioned distribution
$\mathcal{T}^{\pol}(s_t, a_t)$. Expanding the hindsight-weighted expectation and
substituting $\hratio_t = h/\pol$ together with $G_t = g(F)$,
\begin{align*}
  \mathbb{E}\!\left[ \hratio_t\, G_t \right]
  &= \sum_{f'} \mathbb{P}(F = f')\,
     \frac{\mathbb{P}(A_t = a_t \mid F = f')}{\mathbb{P}(A_t = a_t)}\, g(f') \\
  &= \sum_{f'} \mathbb{P}(F = f' \mid A_t = a_t)\, g(f') \\
  &= \mathbb{E}\!\left[ g(F) \mid A_t = a_t \right]
   = \mathbb{E}\!\left[ G_t \mid A_t = a_t \right]
   = Q(s_t, a_t),
\end{align*}
where the second line uses Bayes' rule and the sums are replaced by integrals in
the continuous case.
\end{proof}

\paragraph{Satisfying the assumption in practice.} Proposition~\ref{prop:hindsight-value} requires $G_t = \gamma^{T-t} R(\tau)$ to be a deterministic function of the conditioning. The hindsight model is conditioned on [ hindsight prompt $|$ future $\fut{t}$ $|$ outcome summary $|$ $s_t$ ], where the outcome summary states the success, the reward $R(\tau)$ and the total number of turns $T$, and $s_t$ contains the $t$ turns so far. Hence $T-t$ and $R(\tau)$, and therefore $G_t$, are determined by the conditioning.

\subsection{Sampled-action estimator: Proposition \ref{prop:sampled-bias-main}}
\label{app:sampled-bias}

\begin{proposition}[Sampled-action hindsight estimate]
\label{prop:sampled-bias}
Assume the conditions of Proposition~\ref{prop:hindsight-value}, $|G_t| \le
G_{\max}$, and that $\hratio_t$ is computed from the exact hindsight
distribution $h$. Let $A_t \sim \pol(\cdot \mid s_t)$, let $F = f(T_{>t})$ be
the future of the same rollout, and define the sampled-action estimate
$\widehat{Q}_t := \hratio(A_t, F)\, G_t$. Let $V(s_t) := \mathbb{E}_{\tau \sim
\mathcal{T}^{\pol}(s_t)}[G_t]$ and $Q := Q^{\pol}$. Then, for every $a_t$
with $\pol(a_t \mid s_t) > 0$:
\begin{enumerate}
\item[(i)] \textbf{Target.} $\widetilde{Q}(s_t, a_t) :=
\mathbb{E}\big[\widehat{Q}_t \mid A_t = a_t\big] = \mathbb{E}_{\tau \sim
\mathcal{T}^{\pol}(s_t)}\big[\hratio_t^{\,2}\, G_t\big]$.
\item[(ii)] \textbf{Bias.} $\widetilde{Q}(s_t, a_t) - V(s_t) =
2\,\big(Q(s_t, a_t) - V(s_t)\big) + r(s_t, a_t)$, where
$r(s_t,a_t) := \mathbb{E}_{\tau \sim \mathcal{T}^{\pol}(s_t)}\big[(\hratio_t
- 1)^2\, G_t\big]$ satisfies
$|r(s_t,a_t)| \le G_{\max}\, \chi^2\big(\mathbb{P}(F \mid A_t =
a_t)\,\big\|\,\mathbb{P}(F)\big)$.
\item[(iii)] \textbf{Gradient.} $\mathbb{E}_{A_t \sim
\pol}\big[\nabla_\theta \log \pol(A_t \mid s_t)\, \widehat{Q}_t\big] = 2
\sum_{a} \nabla_\theta \pol(a \mid s_t)\, Q(s_t, a) + \sum_{a} \nabla_\theta
\pol(a \mid s_t)\, r(s_t, a)$.
\end{enumerate}
\end{proposition}

\paragraph{Notation.} We fix the starting state $s_t$ and omit from notation for brevity. All probabilities are over rollouts $\tau \sim \mathcal{T}^{\pol}(s_t)$, as in Appendix \ref{app:hindsight-proof}. Write $A = A_t$, 
$\pi(a) = \pol(a \mid s_t)$, 
$F = f(T_{>t})$, 
$p(f) = \mathbb{P}(F = f)$, 
$p(f \mid a) = \mathbb{P}(F = f \mid A = a)$, and 
$G_t = g(F)$. 

Then
$$\begin{aligned}
    p(f) &= \sum_{a'} \pi(a')\, p(f \mid a') \\
    \hratio(a, f) &= \frac{h(a \mid f)}{\pi(a)} = \frac{p(f \mid a)}{p(f)} \\
    Q(a) &= \mathbb{E}_{F\sim p} \big[ g(f) \mid A=a\big] = \sum_f p(f \mid a)\, g(f) \\
    V &= \mathbb{E}_{F\sim p} \big[ g(f)] = \sum_f p(f)\, g(f)
\end{aligned}$$

Proposition~\ref{prop:hindsight-value} reads $Q(a) = \mathbb{E}_{F\sim p}[\hratio(a,F)\, g(F)]$. We also use
  
  \begin{align}
    \mathbb{E}_{F\sim p}\big[\hratio(a,F)\big] &= \sum_f p(f \mid a) = 1,
  \label{eq:app-mean-one}\\
    \mathbb{E}_{F\sim p}\big[(\hratio(a,F) - 1)^2\big] &= \sum_f
  p(f)\Big(\frac{p(f\mid a)}{p(f)} - 1\Big)^{2} = \chi^2\big(p(\cdot \mid
  a)\,\|\,p\big). \label{eq:app-chi2}
  \end{align}

  \paragraph{(i) Target.}
  Conditioning on $A = a$ fixes the first argument of $\hratio$ to $a$ and makes
  $F \sim p(\cdot \mid a)$:

$$\begin{aligned}
    \widetilde{Q}(a) &= \mathbb{E}\big[\hratio(A,F)\, g(F) \mid A = a\big] = \sum_f p(f \mid a)\, \frac{p(f \mid a)}{p(f)}\, g(f) \\
    &= \sum_f p(f)\, \frac{p(f \mid a)^2}{p(f)^2}\, g(f) = \mathbb{E}_{F\sim p}\big[\hratio^{2}(a,F)\, g(F)\big]
\end{aligned}$$

Compare with Proposition~\ref{prop:hindsight-value}, which samples $F \sim p$ and weights once by $\hratio(a,F)$, giving the measure $p(\cdot\mid a)$. Here $F$ is already distributed as $p(\cdot\mid a)$ and is weighted by $\hratio$ again, giving the measure $p(\cdot\mid a)^2/p$.


\paragraph{(ii) Bias.} Expand $\hratio^2 = 1 + 2(\hratio - 1) + (\hratio - 1)^2$ in (i). Alternately, we set $\hratio=1+\delta$ and get $(1+\delta)^2 = 1 + 2\delta + \delta^2$. We take the first approach:
\[
    \widetilde{Q}(a) = \underbrace{\mathbb{E}_{F\sim p}[g(F)]}_{V} + 2\, \underbrace{\mathbb{E}_{F\sim
  p}\big[(\hratio(a,F) - 1)\, g(F)\big]}_{Q(a) - V} + \underbrace{\mathbb{E}_{F\sim p}\big[(\hratio(a,F)
  - 1)^2\, g(F)\big]}_{:=r(a)}.
\]
The second term follows from Proposition~\ref{prop:hindsight-value}.

Hence $\widetilde{Q}(a) - V = 2(Q(a) - V) + r(a)$. Finally, 
$$\begin{aligned}
    |r(a)| &= |\mathbb{E}_{F\sim p}\big[(\hratio(a,F) - 1)^2  \;g(F)\big]| \leq \mathbb{E}_{F\sim p}\big[(\hratio(a,F) - 1)^2 \;|g(F)|\big] \\
    &\leq G_{\max}\; \mathbb{E}_{F\sim p}\big[(\hratio(a,F) - 1)^2\big] = G_{\max} \; \chi^2(p(\cdot\mid a)\,\|\,p)
\end{aligned}$$

The final simplification uses \eqref{eq:app-chi2}.
Equivalently, as an estimate of $Q$, the bias is $\widetilde{Q}(a) - Q(a) = (Q(a) - V) + r(a)$.

   \paragraph{(iii) Gradient.}
  For reference, the standard single-sample estimate $G_t$ (as in GRPO) satisfies
  $\mathbb{E}[G_t \mid A = a] = Q(a)$. By the tower property and $\pi(a)\nabla_\theta \log
  \pi(a) = \nabla_\theta \pi(a)$, its expected update is the policy gradient at $s_t$:
  \[
    \mathbb{E}\big[\nabla_\theta \log \pi(A)\, G_t\big]
    = \sum_a \pi(a)\, \nabla_\theta \log \pi(a)\, Q(a)
    = \sum_a \nabla_\theta \pi(a)\, Q(a)
    = \sum_a \nabla_\theta \pi(a)\, \big[V + (Q(a) - V)\big].
  \]
  For the sampled-action hindsight estimate, the same steps with $\widetilde{Q}(a)$ in place of
  $Q(a)$ give
  \[
    \mathbb{E}\big[\nabla_\theta \log \pi(A)\, \widehat{Q}_t\big]
    = \sum_a \pi(a)\, \nabla_\theta \log \pi(a)\, \widetilde{Q}(a)
    = \sum_a \nabla_\theta \pi(a)\, \big[V + 2(Q(a) - V) + r(a)\big].
  \]
  Since $\sum_a \pi(a) = 1$, we have $\sum_a \nabla_\theta \pi(a) = 0$, so the terms
  proportional to $V$ vanish in both expressions:

 $$\begin{aligned}
    \underbrace{\mathbb{E}\big[\nabla_\theta \log \pi(A)\, G_t\big]}_{\text{standard}}
    &= \sum_a \nabla_\theta \pi(a)\, Q(a), \\
    \underbrace{\mathbb{E}\big[\nabla_\theta \log \pi(A)\,
  \widehat{Q}_t\big]}_{\text{sampled-action hindsight}}
    &= 2\sum_a \nabla_\theta \pi(a)\, Q(a) \;+\; \sum_a \nabla_\theta \pi(a)\, r(a).
  \end{aligned}$$
  
The sampled-action estimate thus follows twice the standard policy gradient, up to the remainder term in $r$. \qed

  Subtracting any baseline independent of $A$ leaves
  (iii) unchanged, because $\sum_a \nabla_\theta \pi(a) = 0$. Dividing by a
  group standard deviation rescales the update, so the factor $2$ affects only the
  step size.


\subsection{Proof of Proposition~\ref{prop:grpo-decomp}}
\label{app:grpo-decomp-proof}

\begin{proof}
With $\gamma = 1$ we have $\widehat{Q}^{H}_{i,t} = \hratio_{i,t}\, R(\tau_i)$, so the $z$-scored advantage expands as
\begin{align*}
  A^{\text{HA-GRPO}}_{i,t}
  &= \frac{\hratio_{i,t}\, R(\tau_i) - \frac{1}{NT}\sum \hratio_{i,t}\, R(\tau_i)}{\sigma\!\left(\hratio_{i,t}\, R(\tau_i)\right)} \\
  &= \frac{R(\tau_i) + \delta_{i,t} R(\tau_i) - \frac{1}{NT}\sum \bigl(R(\tau_i) + \delta_{i,t} R(\tau_i)\bigr)}{\sigma\!\left(R(\tau_i) + \delta_{i,t} R(\tau_i)\right)} \\
  &= \frac{R(\tau_i) - \frac{1}{NT}\sum R(\tau_i)}{\sigma_{R + \delta R}}
   + \frac{\delta_{i,t} R(\tau_i) - \frac{1}{NT}\sum \delta_{i,t} R(\tau_i)}{\sigma_{R + \delta R}},
\end{align*}
where the sums run over all $NT$ action tokens in the group. The second line substitutes $\hratio_{i,t} = 1 + \delta_{i,t}$, and the third splits the mean-subtracted numerator (mean subtraction is linear) over the shared denominator $\sigma_{R + \delta R} := \sigma(R(\tau_i) + \delta_{i,t} R(\tau_i))$. Recognizing each centered term as a $z$-score, and using $A^{\text{GRPO}}_{i,t} = \bigl(R(\tau_i) - \frac{1}{NT}\sum R(\tau_i)\bigr)/\sigma_R$ standardized over the same group,
\begin{equation*}
  A^{\text{HA-GRPO}}_{i,t}
  = \frac{\sigma_R}{\sigma_{R + \delta R}}\, A^{\text{GRPO}}_{i,t}
  + \frac{\sigma_{\delta R}}{\sigma_{R + \delta R}}\, \zscore\!\bigl(\delta_{i,t} R(\tau_i)\bigr).
\end{equation*}
If $\delta_{i,t} = 0$ for all $(i,t)$, the second term vanishes and $\sigma_{R + \delta R} = \sigma_R$, so $A^{\text{HA-GRPO}}_{i,t} = A^{\text{GRPO}}_{i,t}$.
\end{proof}

\section{Effect of $T_{\text{temp}}$}
\label{app:ttemp}

\begin{figure}[h]
\centering
\includegraphics[width=\linewidth]{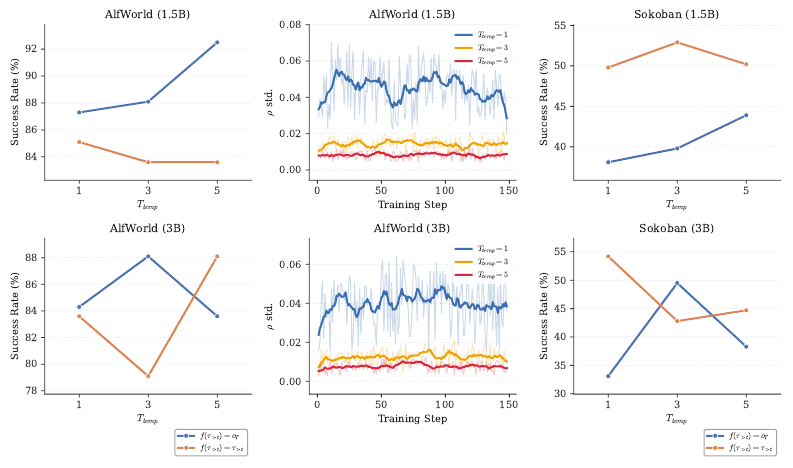}
\caption{Effect of $T_{\text{temp}} \in \{1, 3, 5\}$. Top: Qwen2.5-1.5B-Instruct; bottom: Qwen2.5-3B-Instruct. Left, Right: downstream success rate on ALFWorld and Sokoban for both scoring functions $f$. Middle: the raw hindsight-ratio dispersion ($\hratio$ std.) over training on ALFWorld for each $T_{\text{temp}}$, showing that lower temperatures yield a more dispersed hindsight signal.}
\label{fig:ttemp}
\end{figure}

Figure \ref{fig:ttemp} presents the varation of success rate of ALFWorld and Sokoban with Qwen2.5-1.5B/3B-Instruct with tempering temperature. Higher setting, reduces the variation in hindsight signal which can driven down both estimation noise and credit signal.

\section{Training Step Time Analysis}
\label{app:step-time}

We compare the training step time of LHCA and HCAPO, the closest baseline in cost. The two methods differ only in credit assignment while the generation, actor update and other components are same. Generation dominates the step time (77--88\% of HCAPO's step on ALFWorld). HCAPO scores with one no-grad forward pass of the policy while LHCA updates its LoRA adapter (forward and backward) and then scores. With an efficient credit pass (adapter on the policy's backbone, packed sequences, scoring after the update), LHCA with $o_T$ is within 6--19\% of HCAPO's step time (Table~\ref{tab:step-time}). Our training runs used a slower and simpler research implementation of the same computation.

\begin{table}[h]
\small
\centering
\caption{Training step time (s) of HCAPO and LHCA, and their ratio.}
\label{tab:step-time}
\renewcommand{\arraystretch}{1.1}
\begin{tabular}{l ccc}
\toprule
Setting & HCAPO ($o_T$ / $\tau_{>t}$) & LHCA ($o_T$ / $\tau_{>t}$) & LHCA / HCAPO ($o_T$ / $\tau_{>t}$) \\
\midrule
ALFWorld 1.5B & 236 / 242 & 251 / 333 & 1.06 / 1.37 \\
ALFWorld 3B & 426 / 473 & 458 / 616 & 1.07 / 1.30 \\
ALFWorld 7B & 682 / 694 & 737 / 914 & 1.08 / 1.32 \\
Sokoban 3B & 388 / 394 & 462 / 774 & 1.19 / 1.97 \\
Sokoban 7B & 779 / 795 & 878 / 1315 & 1.13 / 1.65 \\
\bottomrule
\end{tabular}
\end{table}

\section{Hyperparameter and Implementation Details}
\label{app:training-details}

\vspace{-1em}\paragraph{Hyperparameters for ALFWorld.} All methods share identical base hyperparameters. The maximum prompt length is 2048 tokens and the maximum response length is 512 tokens. Each episode allows up to 50 environment steps. The actor learning rate is 1e-6 (all methods are critic-free, GRPO-style). The reward is rule-based: +10 on task success plus a fractional goal-condition-success shaping term in [0,1]; invalid actions are penalized with a policy-loss coefficient of 0.1. For all group-based methods (GRPO, HCAPO, LHCA, and the frozen-adapter variant) we use a group size of G = 8 and sample 16 groups per rollout, giving 16 x 8 = 128 parallel environments. The rollout temperature is 1.0 and the validation temperature is 0.4 (sampling enabled), the PPO mini-batch size is 256, the clip ratio is 0.2, and the KL-loss coefficient $\beta_{KL}$ is 0.01 ($low_var_kl$ applied as a loss). We use in distribution eval for validation and unseen tasks as final test set.

\vspace{-1em}\paragraph{Hyperparameters for Sokoban.} We use the 5x5 single-box text (ASCII) variant with search depth 30. The maximum prompt and response lengths are 2048 and 512 tokens. Each episode is limited to 15 environment steps. The actor learning rate is 1e-6. We use the standard gym-Sokoban shaped reward (step penalty -0.1, box-on-target +1, box-off-target -1, puzzle solved +10, invalid action -1) and keep the additional policy-loss invalid-action penalty coefficient as 0.1. These intermediate rewards are summed to create a trajectory-level sparse reward to match our setting. All group-based methods use G = 16 and sample 32 groups per rollout, i.e. 32 x 16 = 512 parallel environments. The rollout temperature is 1.0 and the validation temperature is 0.4. The PPO mini-batch size is 256 for the HCA-family methods and 128 for the GRPO baseline; the ppo clip ratio is 0.2 and $\beta_{KL}$ = 0.001.

\vspace{-1em}\paragraph{Hyperparameters for BabyAI.} The maximum prompt length is 5120 tokens and the maximum response length is 512 tokens (max model length 5632); an observation history window of 5 turns is used. Each episode allows up to 20 environment steps. The actor learning rate is 1e-6. The reward is the native BabyAI success reward (higher for faster completion), with success defined as reward $>$ 0; the invalid-action penalty coefficient is 0.1. All group-based methods use G = 8 and sample 16 groups per rollout (16 x 8 = 128 parallel environments). Both the rollout and validation temperatures are 1.0. The PPO mini-batch size is 64, the clip ratio is 0.2, and $\beta_{KL}$ = 0.01.

\vspace{-1em}\paragraph{Computing Details.} Experiments with Qwen2.5-1.5B/3B/7B-Instruct were run on single nodes with 8$\times$A100 (40GB) or 4-8$\times$H100 GPUs. All methods are trained for 150 steps, and we report the final checkpoint's success rate, with 5 training seeds (3 on BabyAI). All methods use the bypass-mode rollout log-prob reuse, in which the rollout log-probs are taken directly as the behavior policy's old log-probs.

\vspace{-1em}\paragraph{Optimizers.} The policy is trained with AdamW (learning rate $10^{-6}$, $\beta = (0.9, 0.999)$, weight decay 0.01, constant schedule). The hindsight LoRA adapter (rank 32, $\alpha = 64$) has its own AdamW optimizer (weight decay 0.01) and is trained only on its reconstruction loss \eqref{eq:biha-loss}, so the two losses never interact.

\paragraph{LHCA implementation details.}
Algorithm \ref{alg:lhca} shows the core update; in experiments, we first normalize the hindsight ratios within each trajectory and clip them as in \eqref{eq:rho-new}. Using the resulting $\hratio'_{i,t}$, we compute the hindsight advantage, apply the do-no-harm mask, and then add the GRPO macro term:
\begin{align*}
  A^{H}_{i,t} &= \zscore\!\left(\hratio'_{i,t}\,\gamma^{T_i-t}R(\tau_i)\right), \\
  \widetilde{A}^{H}_{i,t} &=
  \begin{cases}
    \max\{A^{H}_{i,t},0\}, & \text{if trajectory $i$ succeeds}, \\
    A^{H}_{i,t}, & \text{otherwise},
  \end{cases} \\
  \hat{A}_{i,t} &= A^{\mathrm{GRPO}}_i + \omega\,\widetilde{A}^{H}_{i,t},
\end{align*}
where $T_i$ is the number of turns in trajectory $i$. The final advantage $\hat{A}_{i,t}$ is broadcast to the action tokens in \eqref{eq:grpo-objective}. Thus, the mask acts on the hindsight term before the GRPO term is added.

\paragraph{LHCA Specific Hyperparameters} The hindsight importance ratio $\rho_{i,t}$ is clipped to [$C_{min}$, $C_{max}$] = [0.6, 1.4]. The micro-advantage weight omega is 1.0, the discount factor gamma (used in the $\gamma^{T-t}$ term) is 0.95. The online LoRA credit adapter (LHCA only) is warmed up for 10 steps before its micro-advantage is applied, and is refreshed online during training with an adapter learning rate of 2e-5 for the 1.5B and 3B models and 1e-5 for the 7B models.

\paragraph{Hindsight temperature.} Each method has its own temperature $T_{\text{temp}}$, selected for each method, environment and future statistic by a sweep over $\{1, 3, 5\}$ at 1.5B and 3B. The 7B value is the best $T_{\text{temp}}$ averaged over the 1.5B and 3B sweeps (Table~\ref{tab:ttemp-values}).

\begin{table}[h]
\small
\centering
\caption{Hindsight temperature $T_{\text{temp}}$ used for each method, future statistic and setting.}
\label{tab:ttemp-values}
\renewcommand{\arraystretch}{1.1}
\begin{tabular}{l c ccc}
\toprule
Method & $\fut{t}$ & ALFWorld 1.5B / 3B / 7B & Sokoban 1.5B / 3B / 7B & BabyAI 7B \\
\midrule
HCAPO & $o_T$ & 5 / 3 / 3 & 1 / 5 / 5 & 3 \\
HCAPO & $\tau_{>t}$ & 5 / 3 / 3 & 1 / 5 / 5 & 3 \\
LHCA & $o_T$ & 5 / 5 / 5 & 5 / 3 / 3 & 3 \\
LHCA & $\tau_{>t}$ & 3 / 5 / 5 & 3 / 1 / 3 & 3 \\
\bottomrule
\end{tabular}
\end{table}

\section{Extended Results}
\label{app:extended-results}

We report the success rate of every training seed after 150 training steps on ALFWorld (Table~\ref{tab:allres-alf}; Table~\ref{tab:main-results} uses \texttt{eval\_out\_of\_distribution}) and on Sokoban and BabyAI (Table~\ref{tab:allres-sok-babyai}). $^\dagger$ marks a collapsed run that is excluded from the statistics in Table~\ref{tab:main-results}. Given the sensitivity in downstream results at our scale, it is hard to resolve the differences between various methods we consider at this scale. Increasing training steps, maximum turn length, model scale, number of seeds can reduce the per-setting uncertainty but also increases compute requirements. We provide a discussion on variance in Section \ref{app:variance}.

\subsection{Training Curves}
\label{app:training-curves}

\begin{figure}[h!]
\centering
\includegraphics[width=\linewidth,height=0.8\textheight,keepaspectratio]{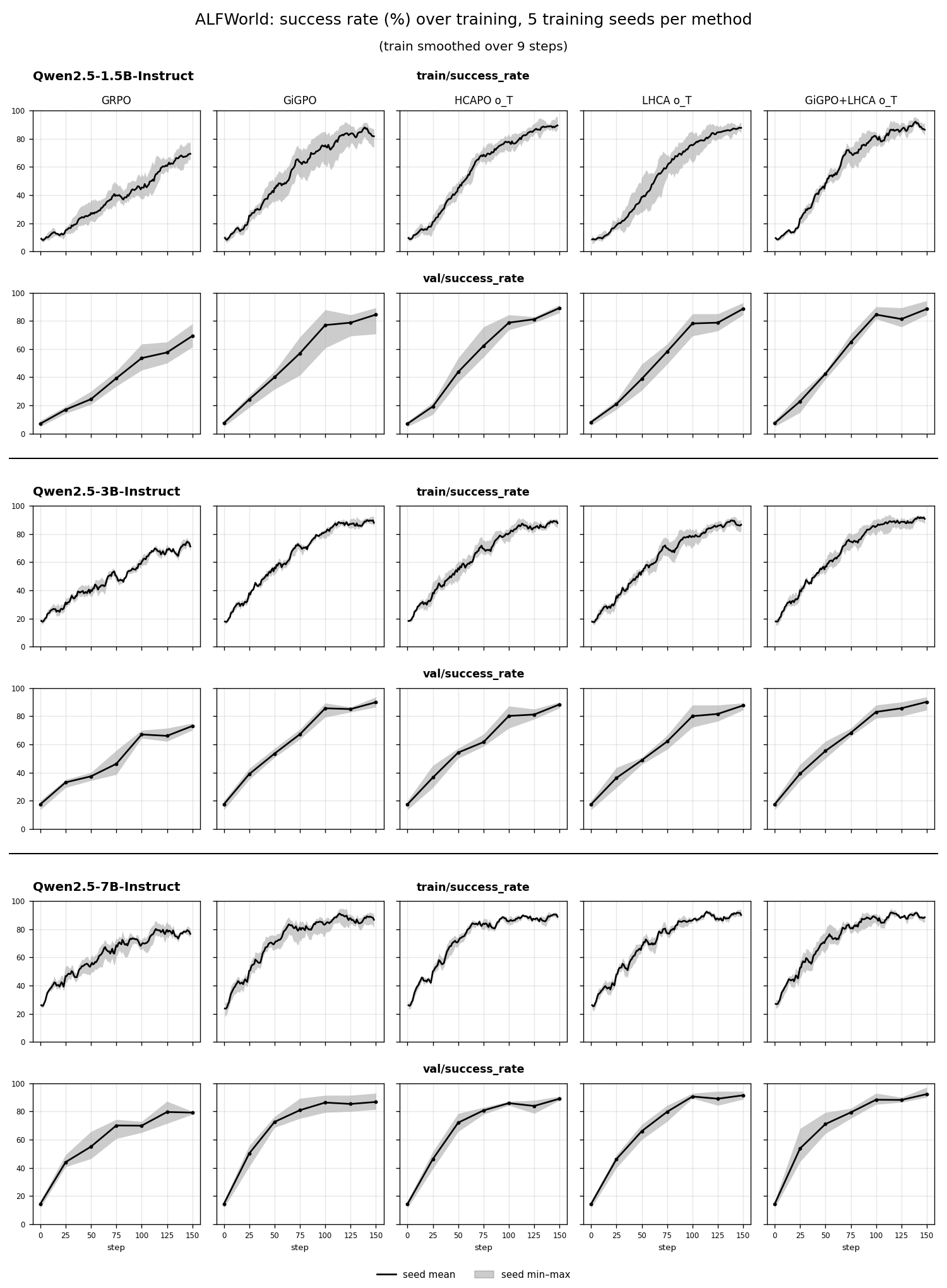}
\caption{Training curves on ALFWorld with $\fut{t} = o_T$: GRPO, GiGPO, HCAPO, LHCA and GiGPO+LHCA. This and Figures~\ref{fig:curves-alf-tau}--\ref{fig:curves-sok-foresight} cover every method and model size (Qwen2.5-1.5B/3B/7B-Instruct, 5 training seeds each). For each model size, the upper row is the training success rate (smoothed over 9 steps) and the lower row is the validation success rate; lines give the seed mean and shading the seed min--max range.}
\label{fig:curves-alf-oT}
\end{figure}

\begin{figure}[p]
\centering
\includegraphics[width=\linewidth,height=0.88\textheight,keepaspectratio]{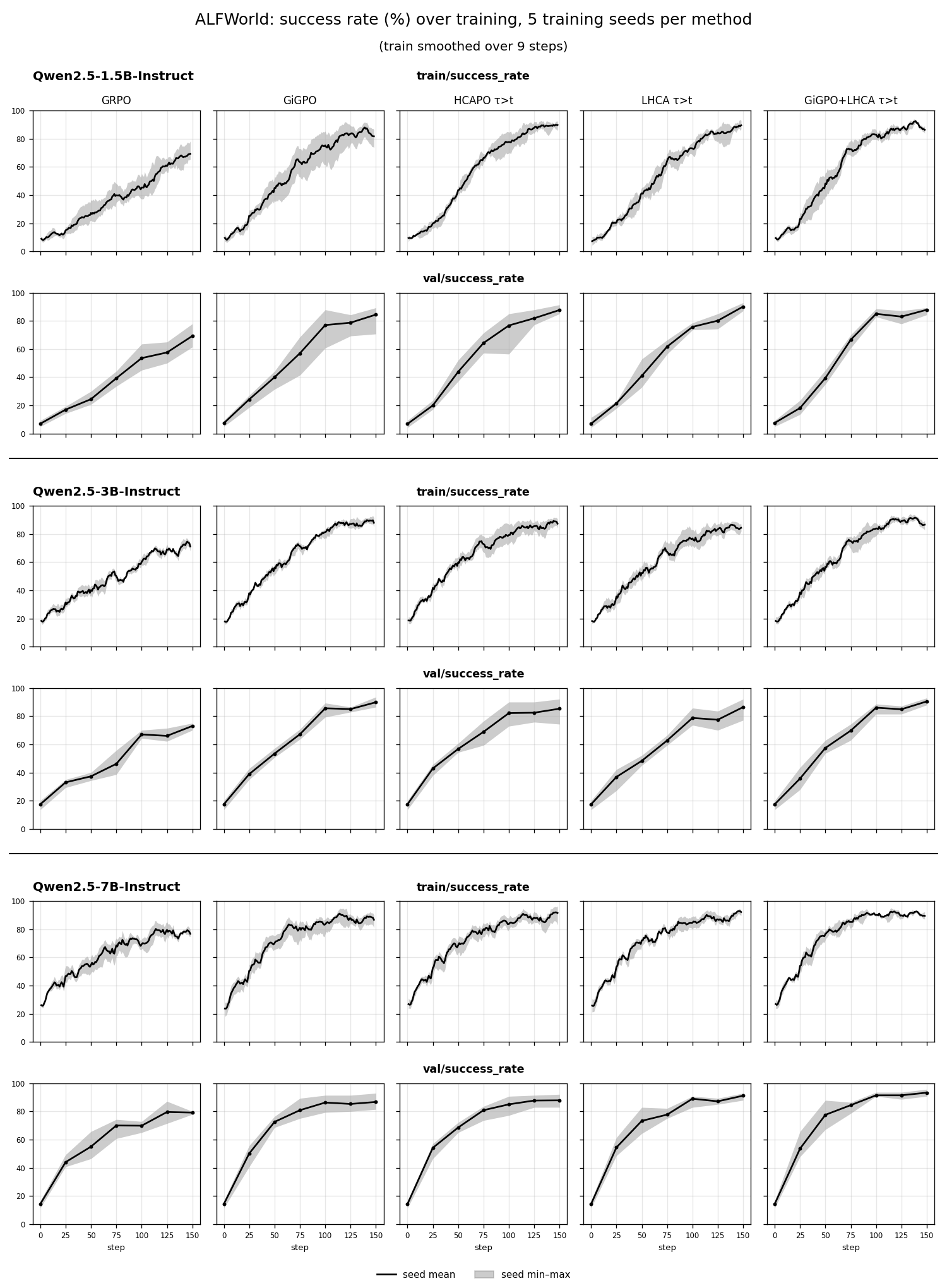}
\caption{Training curves on ALFWorld with $\fut{t} = \tau_{>t}$: GRPO, GiGPO, HCAPO, LHCA and GiGPO+LHCA.}
\label{fig:curves-alf-tau}
\end{figure}

\begin{figure}[p]
\centering
\includegraphics[width=\linewidth,height=0.88\textheight,keepaspectratio]{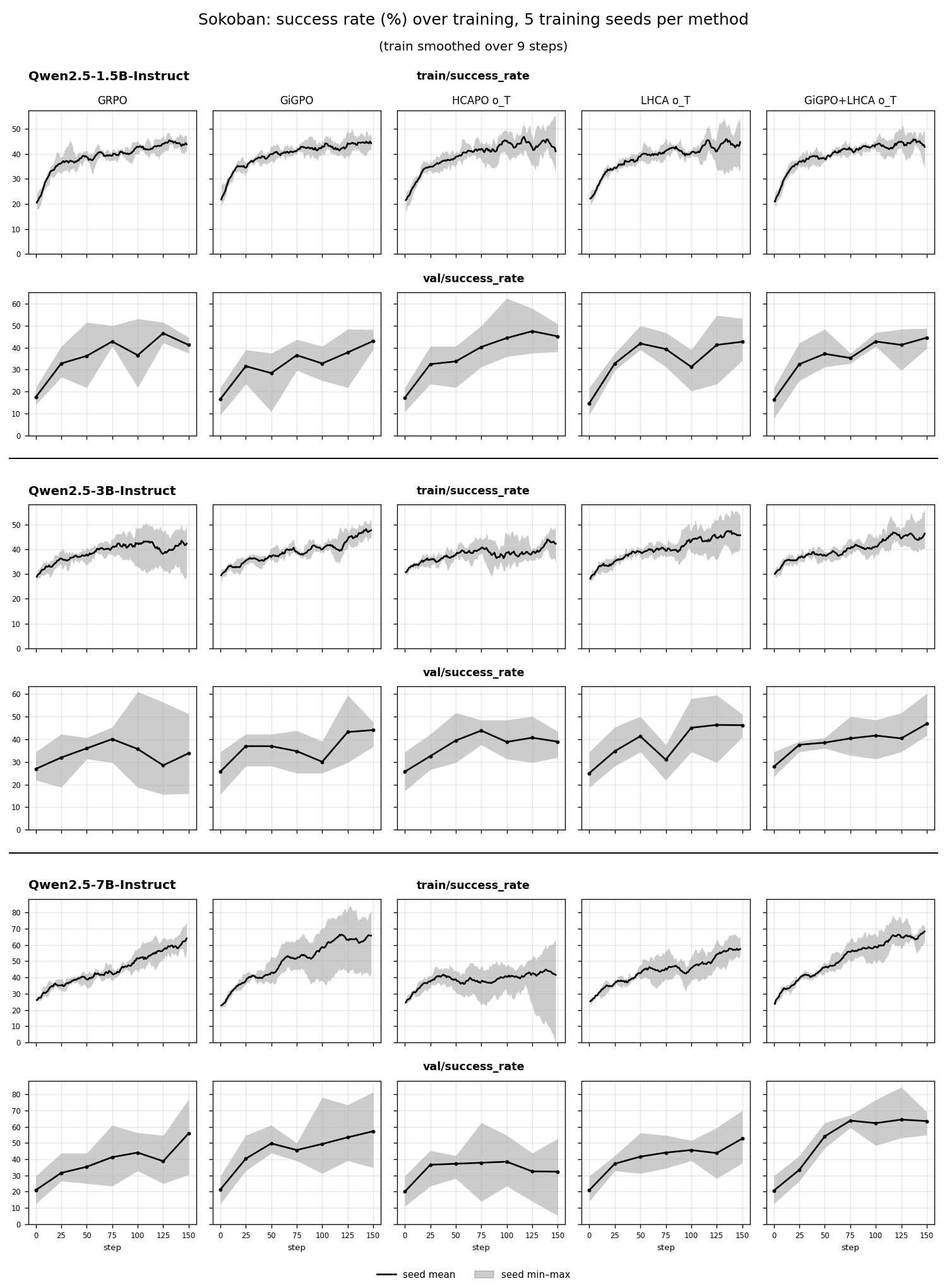}
\caption{Training curves on Sokoban with $\fut{t} = o_T$: GRPO, GiGPO, HCAPO, LHCA and GiGPO+LHCA.}
\label{fig:curves-sok-oT}
\end{figure}

\begin{figure}[p]
\centering
\includegraphics[width=\linewidth,height=0.88\textheight,keepaspectratio]{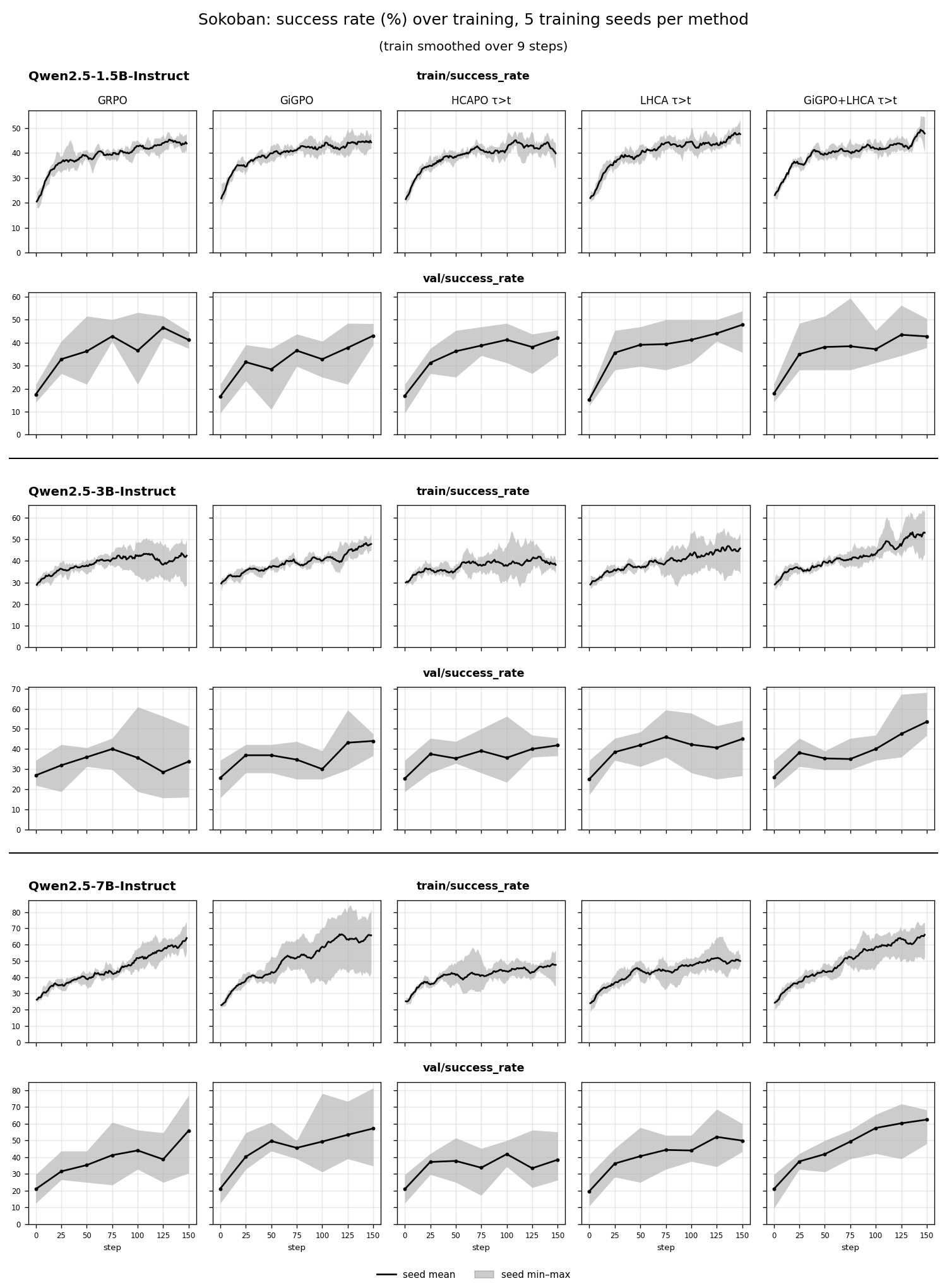}
\caption{Training curves on Sokoban with $\fut{t} = \tau_{>t}$: GRPO, GiGPO, HCAPO, LHCA and GiGPO+LHCA.}
\label{fig:curves-sok-tau}
\end{figure}

\begin{figure}[p]
\centering
\includegraphics[width=\linewidth,height=0.88\textheight,keepaspectratio]{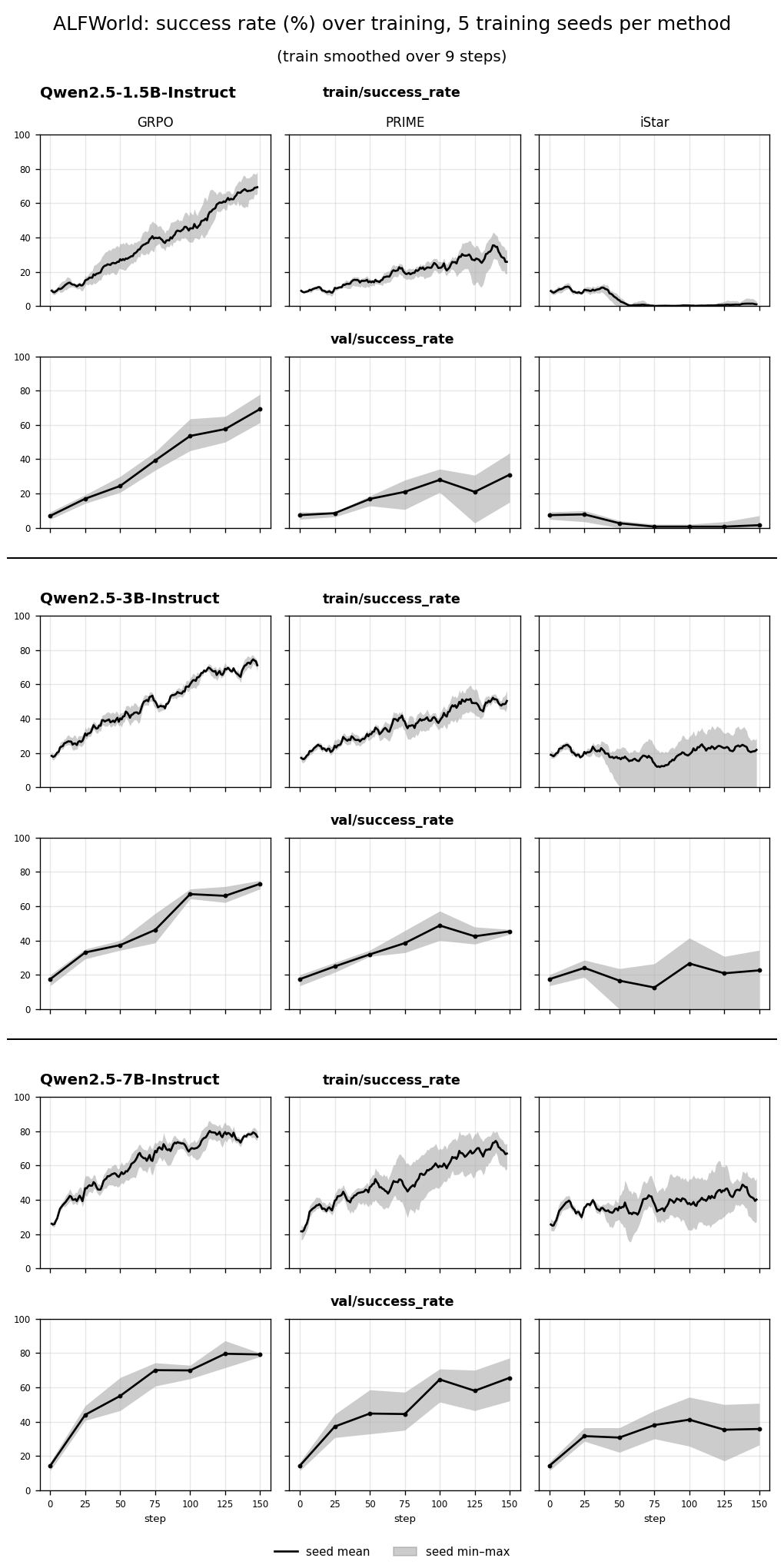}
\caption{Training curves of the foresight baselines on ALFWorld: GRPO, PRIME and iStar.}
\label{fig:curves-alf-foresight}
\end{figure}

\begin{figure}[p]
\centering
\includegraphics[width=\linewidth,height=0.88\textheight,keepaspectratio]{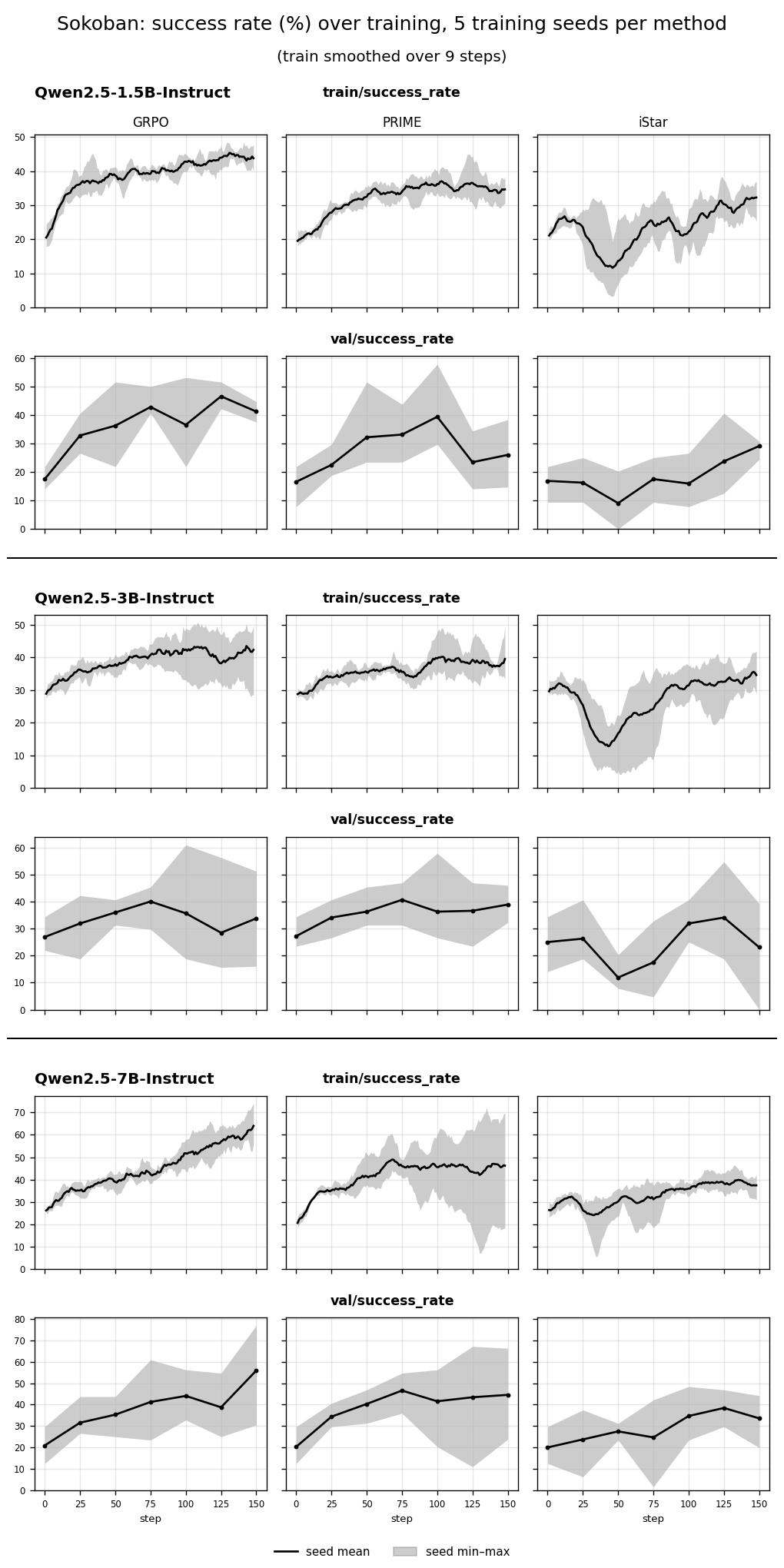}
\caption{Training curves of the foresight baselines on Sokoban: GRPO, PRIME and iStar.}
\label{fig:curves-sok-foresight}
\end{figure}

At each logged step, we plot (Figures 
\ref{fig:curves-alf-oT}, 
\ref{fig:curves-alf-tau},
\ref{fig:curves-sok-oT}, 
\ref{fig:curves-sok-tau}, 
\ref{fig:curves-alf-foresight}, 
and \ref{fig:curves-sok-foresight}) the seed mean of all training seeds and shade the min and max to highlight the variance in training and valication curves. Validation success rate is nearly uninterpretable if we consider curves of multiple seeds.


\begin{table}[h]
\footnotesize
\centering
\caption{Per-seed success rate (\%) on ALFWorld (\emph{All}) with Qwen2.5-1.5B/3B/7B-Instruct on the \texttt{eval\_out\_of\_distribution} (unseen tasks) and \texttt{eval\_in\_distribution} (seen tasks).}
\label{tab:allres-alf}
\setlength{\tabcolsep}{11pt}
\renewcommand{\arraystretch}{0.92}
\begin{tabular}{l c ccc@{\hspace{40pt}}ccc}
\toprule
& & \multicolumn{3}{c@{\hspace{40pt}}}{\makebox[0pt]{\scriptsize\bfseries\texttt{eval\_out\_of\_distribution}}} & \multicolumn{3}{@{}c}{\makebox[0pt]{\scriptsize\bfseries\texttt{eval\_in\_distribution}}} \\
\cmidrule(lr){3-5} \cmidrule(lr){6-8}
Method & Seed & 1.5B & 3B & 7B & 1.5B & 3B & 7B \\
\midrule
\multirow{5}{*}{GRPO} & 0 & 64.9 & 69.4 & 74.6 & 61.4 & 71.4 & 78.6 \\
 & 1 & 59.7 & 72.4 & 85.1 & 65.7 & 70.0 & 79.3 \\
 & 2 & 71.6 & 70.9 & 79.1 & 77.1 & 74.3 & 80.0 \\
 & 3 & 61.9 & 76.1 & 81.3 & 64.3 & 75.0 & 77.9 \\
 & 4 & 74.6 & 76.9 & 80.6 & 77.9 & 74.3 & 80.0 \\
\midrule
\multirow{5}{*}{PRIME} & 0 & 17.9 & 47.0 & 60.4 & 15.0 & 43.6 & 69.3 \\
 & 1 & 30.6 & 45.5 & 70.1 & 32.9 & 44.3 & 77.1 \\
 & 2 & 29.9 & 47.8 & 67.2 & 42.9 & 46.4 & 52.1 \\
 & 3 & 14.2 & 44.8 & 52.2 & 20.7 & 46.4 & 52.9 \\
 & 4 & 38.1 & 46.3 & 75.4 & 43.6 & 45.7 & 76.4 \\
\midrule
\multirow{5}{*}{iStar} & 0 & 0.0 & 26.1 & 32.8 & 0.0 & 26.4 & 30.0 \\
 & 1 & 3.0 & 23.9 & 53.7 & 0.7 & 21.4 & 50.7 \\
 & 2 & 6.0 & 21.6 & 33.6 & 7.1 & 34.3 & 33.6 \\
 & 3 & 0.0 & 33.6 & 32.1 & 0.0 & 30.7 & 26.4 \\
 & 4 & 0.0 & 0.0$^\dagger$ & 38.1 & 0.0 & 0.0$^\dagger$ & 37.9 \\
\midrule
\multirow{5}{*}{GiGPO} & 0 & 89.6 & 83.6 & 90.3 & 88.6 & 87.9 & 88.6 \\
 & 1 & 90.3 & 91.0 & 73.9 & 88.6 & 92.1 & 81.4 \\
 & 2 & 88.1 & 85.1 & 93.3 & 89.3 & 86.4 & 92.9 \\
 & 3 & 79.1 & 85.8 & 87.3 & 85.0 & 89.3 & 89.3 \\
 & 4 & 73.1 & 88.8 & 74.6 & 70.7 & 93.6 & 81.4 \\
\midrule
\multirow{5}{*}{HCAPO ($o_T$)} & 0 & 91.0 & 82.1 & 79.9 & 91.4 & 90.0 & 87.9 \\
 & 1 & 91.8 & 85.1 & 88.8 & 91.4 & 88.6 & 87.9 \\
 & 2 & 85.8 & 86.6 & 86.6 & 88.6 & 88.6 & 90.7 \\
 & 3 & 87.3 & 83.6 & 82.1 & 85.7 & 85.7 & 89.3 \\
 & 4 & 84.3 & 85.8 & 85.8 & 88.6 & 88.6 & 89.3 \\
\midrule
\multirow{5}{*}{HCAPO ($\tau_{>t}$)} & 0 & 89.6 & 82.8 & 85.8 & 91.4 & 74.3 & 92.1 \\
 & 1 & 91.0 & 87.3 & 82.1 & 86.4 & 78.6 & 83.6 \\
 & 2 & 82.1 & 87.3 & 86.6 & 85.0 & 92.1 & 91.4 \\
 & 3 & 86.6 & 86.6 & 90.3 & 86.4 & 92.1 & 82.9 \\
 & 4 & 83.6 & 91.8 & 91.0 & 89.3 & 89.3 & 89.3 \\
\midrule
\multirow{5}{*}{LHCA ($o_T$)} & 0 & 92.5 & 83.6 & 88.1 & 92.9 & 88.6 & 91.4 \\
 & 1 & 85.8 & 82.8 & 90.3 & 84.3 & 84.3 & 92.1 \\
 & 2 & 77.6 & 83.6 & 87.3 & 86.4 & 89.3 & 94.3 \\
 & 3 & 88.1 & 85.1 & 89.6 & 87.9 & 89.3 & 90.7 \\
 & 4 & 91.0 & 86.6 & 82.8 & 91.4 & 86.4 & 88.6 \\
\midrule
\multirow{5}{*}{LHCA ($\tau_{>t}$)} & 0 & 83.6 & 88.1 & 90.3 & 87.9 & 87.9 & 90.7 \\
 & 1 & 82.8 & 88.8 & 85.8 & 92.9 & 86.4 & 92.9 \\
 & 2 & 86.6 & 80.6 & 89.6 & 90.7 & 77.1 & 92.9 \\
 & 3 & 91.0 & 85.1 & 86.6 & 87.1 & 88.6 & 87.9 \\
 & 4 & 90.3 & 86.6 & 87.3 & 92.1 & 92.1 & 91.4 \\
\midrule
\multirow{5}{*}{GiGPO+LHCA ($o_T$)} & 0 & 82.8 & 90.3 & 85.1 & 84.3 & 91.4 & 90.7 \\
 & 1 & 86.6 & 93.3 & 89.6 & 86.4 & 90.7 & 90.0 \\
 & 2 & 79.9 & 91.0 & 91.0 & 88.6 & 84.3 & 91.4 \\
 & 3 & 84.3 & 93.3 & 85.1 & 88.6 & 93.6 & 92.1 \\
 & 4 & 88.1 & 91.0 & 93.3 & 94.3 & 90.7 & 97.1 \\
\midrule
\multirow{5}{*}{GiGPO+LHCA ($\tau_{>t}$)} & 0 & 85.1 & 91.8 & 92.5 & 84.3 & 87.9 & 92.9 \\
 & 1 & 84.3 & 87.3 & 89.6 & 87.9 & 90.0 & 90.7 \\
 & 2 & 88.8 & 91.0 & 92.5 & 88.6 & 89.3 & 95.7 \\
 & 3 & 90.3 & 88.1 & 88.8 & 89.3 & 92.9 & 94.3 \\
 & 4 & 89.6 & 85.8 & 89.6 & 89.3 & 92.1 & 92.9 \\
\bottomrule
\end{tabular}
\end{table}
\clearpage

\begin{table}[p]
\footnotesize
\centering
\caption{Per-seed success rate (\%) on Sokoban with Qwen2.5-1.5B/3B/7B-Instruct (left) and on BabyAI (\emph{All}) with Qwen2.5-7B-Instruct (right).}
\label{tab:allres-sok-babyai}
\renewcommand{\arraystretch}{0.92}
\begin{minipage}[t]{0.56\linewidth}
\centering
\setlength{\tabcolsep}{6pt}
\begin{tabular}[t]{l c ccc}
\toprule
& & \multicolumn{3}{c}{Sokoban} \\
\cmidrule(lr){3-5}
Method & Seed & 1.5B & 3B & 7B \\
\midrule
\multirow{5}{*}{GRPO} & 0 & 43.3 & 33.0 & 49.1 \\
 & 1 & 37.5 & 51.2 & 77.0 \\
 & 2 & 44.7 & 16.0 & 60.3 \\
 & 3 & 39.1 & 45.3 & 62.8 \\
 & 4 & 41.4 & 23.3 & 30.5 \\
\midrule
\multirow{5}{*}{PRIME} & 0 & 14.7 & 32.2 & 55.8 \\
 & 1 & 15.6 & 34.2 & 23.8 \\
 & 2 & 23.3 & 36.7 & 66.3 \\
 & 3 & 38.0 & 45.2 & 24.7 \\
 & 4 & 38.4 & 46.0 & 52.2 \\
\midrule
\multirow{5}{*}{iStar} & 0 & 30.8 & 31.1 & 19.9 \\
 & 1 & 29.3 & 0.0$^\dagger$ & 35.6 \\
 & 2 & 24.4 & 28.7 & 44.2 \\
 & 3 & 30.2 & 39.2 & 30.0 \\
 & 4 & 30.8 & 16.3 & 38.3 \\
\midrule
\multirow{5}{*}{GiGPO} & 0 & 48.3 & 36.7 & 34.8 \\
 & 1 & 42.3 & 46.9 & 81.4 \\
 & 2 & 44.7 & 45.0 & 54.8 \\
 & 3 & 40.8 & 47.5 & 76.0 \\
 & 4 & 39.1 & 43.8 & 39.1 \\
\midrule
\multirow{5}{*}{HCAPO ($o_T$)} & 0 & 47.8 & 31.9 & 38.8 \\
 & 1 & 40.3 & 43.4 & 27.6 \\
 & 2 & 48.7 & 42.3 & 52.7 \\
 & 3 & 50.8 & 34.5 & 37.2 \\
 & 4 & 38.1 & 42.2 & 5.3 \\
\midrule
\multirow{5}{*}{HCAPO ($\tau_{>t}$)} & 0 & 42.2 & 41.7 & 26.3 \\
 & 1 & 45.0 & 45.5 & 35.6 \\
 & 2 & 34.5 & 36.6 & 33.4 \\
 & 3 & 43.1 & 43.1 & 42.1 \\
 & 4 & 45.5 & 42.2 & 55.2 \\
\midrule
\multirow{5}{*}{LHCA ($o_T$)} & 0 & 43.9 & 49.5 & 51.3 \\
 & 1 & 39.0 & 51.0 & 70.0 \\
 & 2 & 34.1 & 41.9 & 53.8 \\
 & 3 & 43.1 & 47.5 & 50.6 \\
 & 4 & 53.3 & 40.8 & 37.6 \\
\midrule
\multirow{5}{*}{LHCA ($\tau_{>t}$)} & 0 & 52.9 & 54.2 & 60.1 \\
 & 1 & 49.4 & 26.7 & 43.3 \\
 & 2 & 47.0 & 48.3 & 51.1 \\
 & 3 & 35.8 & 45.9 & 50.9 \\
 & 4 & 53.8 & 49.7 & 44.4 \\
\midrule
\multirow{5}{*}{GiGPO+LHCA ($o_T$)} & 0 & 40.2 & 43.1 & 68.6 \\
 & 1 & 47.5 & 41.6 & 56.7 \\
 & 2 & 39.7 & 44.8 & 54.8 \\
 & 3 & 46.4 & 60.1 & 68.1 \\
 & 4 & 48.8 & 44.1 & 69.1 \\
\midrule
\multirow{5}{*}{GiGPO+LHCA ($\tau_{>t}$)} & 0 & 41.9 & 50.9 & 66.5 \\
 & 1 & 43.9 & 68.1 & 68.4 \\
 & 2 & 50.5 & 51.3 & 64.5 \\
 & 3 & 37.8 & 46.7 & 48.1 \\
 & 4 & 39.6 & 50.6 & 65.0 \\
\bottomrule
\end{tabular}
\end{minipage}%
\hfill
\begin{minipage}[t]{0.40\linewidth}
\centering
\setlength{\tabcolsep}{6pt}
\begin{tabular}[t]{l c c}
\toprule
& & BabyAI \\
\cmidrule(lr){3-3}
Method & Seed & 7B \\
\midrule
\multirow{3}{*}{GRPO} & 0 & 38.0 \\
 & 1 & 28.0 \\
 & 2 & 37.0 \\
\midrule
\multirow{3}{*}{PRIME} & 0 & 28.0 \\
 & 1 & 29.0 \\
 & 2 & 28.5 \\
\midrule
\multirow{3}{*}{iStar} & 0 & 0.0 \\
 & 1 & 11.0 \\
 & 2 & 0.0 \\
\midrule
\multirow{3}{*}{GiGPO} & 0 & 38.5 \\
 & 1 & 26.5 \\
 & 2 & 39.0 \\
\midrule
\multirow{3}{*}{HCAPO ($o_T$)} & 0 & 35.5 \\
 & 1 & 33.5 \\
 & 2 & 37.5 \\
\midrule
\multirow{3}{*}{HCAPO ($\tau_{>t}$)} & 0 & 32.0 \\
 & 1 & 30.0 \\
 & 2 & 37.5 \\
\midrule
\multirow{3}{*}{LHCA ($o_T$)} & 0 & 42.5 \\
 & 1 & 39.5 \\
 & 2 & 39.0 \\
\midrule
\multirow{3}{*}{LHCA ($\tau_{>t}$)} & 0 & 41.5 \\
 & 1 & 37.5 \\
 & 2 & 39.5 \\
\bottomrule
\end{tabular}
\end{minipage}
\end{table}
\clearpage

\clearpage

\subsection{Uniform Credit ($\hratio=1$) Across Settings}
\label{app:rhoone}

Table~\ref{tab:rhoone-allcells} compares $\hratio=1$ with full LHCA and GRPO for both future statistics on ALFWorld, Sokoban and BabyAI.

\begin{table}[h!]
\centering
\caption{$\hratio=1$ (no credit) compared with full LHCA and GRPO across environments and future statistics. Median$\pm$MAD; LHCA and GRPO over 5 training seeds and $\hratio=1$ over 3 on ALFWorld and Sokoban, all methods over 3 on BabyAI. $\Delta$ is the change from LHCA in the same row. The last column reports the probability of improvement \citep{agarwal2021deep}. Final row averages it over all six settings, with a 95\% stratified-bootstrap CI.}
\label{tab:rhoone-allcells}
\setlength{\tabcolsep}{5pt}


\begin{tabular}{l c >{\columncolor{gray!12}}c c c}
\toprule
Environment & Statistic & LHCA & $\hratio=1$ & $P(\text{LHCA} > \hratio{=}1)$ \\
\midrule
\multirow{2}{*}{\shortstack[l]{ALFWorld\\{\scriptsize Qwen2.5-1.5B}}}
  & $o_T$        & $88.1_{\pm 2.9}$ & $87.3_{\pm 0.0}$ \deltadown{0.8} & $0.58$ \\
  & $\tau_{>t}$  & $86.6_{\pm 3.7}$ & $82.1_{\pm 0.0}$ \deltadown{4.5} & $0.83$ \\
\cmidrule(lr){1-5}
\multirow{2}{*}{\shortstack[l]{Sokoban\\{\scriptsize Qwen2.5-1.5B}}}
  & $o_T$        & $43.1_{\pm 4.1}$ & $39.1_{\pm 1.1}$ \deltadown{4.0} & $0.67$ \\
  & $\tau_{>t}$  & $49.4_{\pm 3.5}$ & $42.7_{\pm 5.1}$ \deltadown{6.7} & $0.72$ \\
\cmidrule(lr){1-5}
\multirow{2}{*}{\shortstack[l]{BabyAI\\{\scriptsize Qwen2.5-7B}}}
  & $o_T$        & $39.5_{\pm 0.5}$ & $37.0_{\pm 0.0}$ \deltadown{2.5} & $0.94$ \\
  & $\tau_{>t}$  & $39.5_{\pm 2.0}$ & $40.0_{\pm 1.5}$ \deltaup{0.5}   & $0.39$ \\
\midrule
\multicolumn{4}{l}{Aggregate over all six settings} & $\mathbf{0.69}$ {\scriptsize $[0.54, 0.83]$} \\
\bottomrule
\end{tabular}

\end{table}

\FloatBarrier
\section{Results Variance Analysis}
\label{app:variance}

\begin{figure}[h!]
\centering
\caption{Run-to-run variance on Sokoban. Each point is one evaluation (5 evals per training seed, coloured by seed) for each method and model size; the numbers under each method give the range.}
\includegraphics[width=\linewidth]{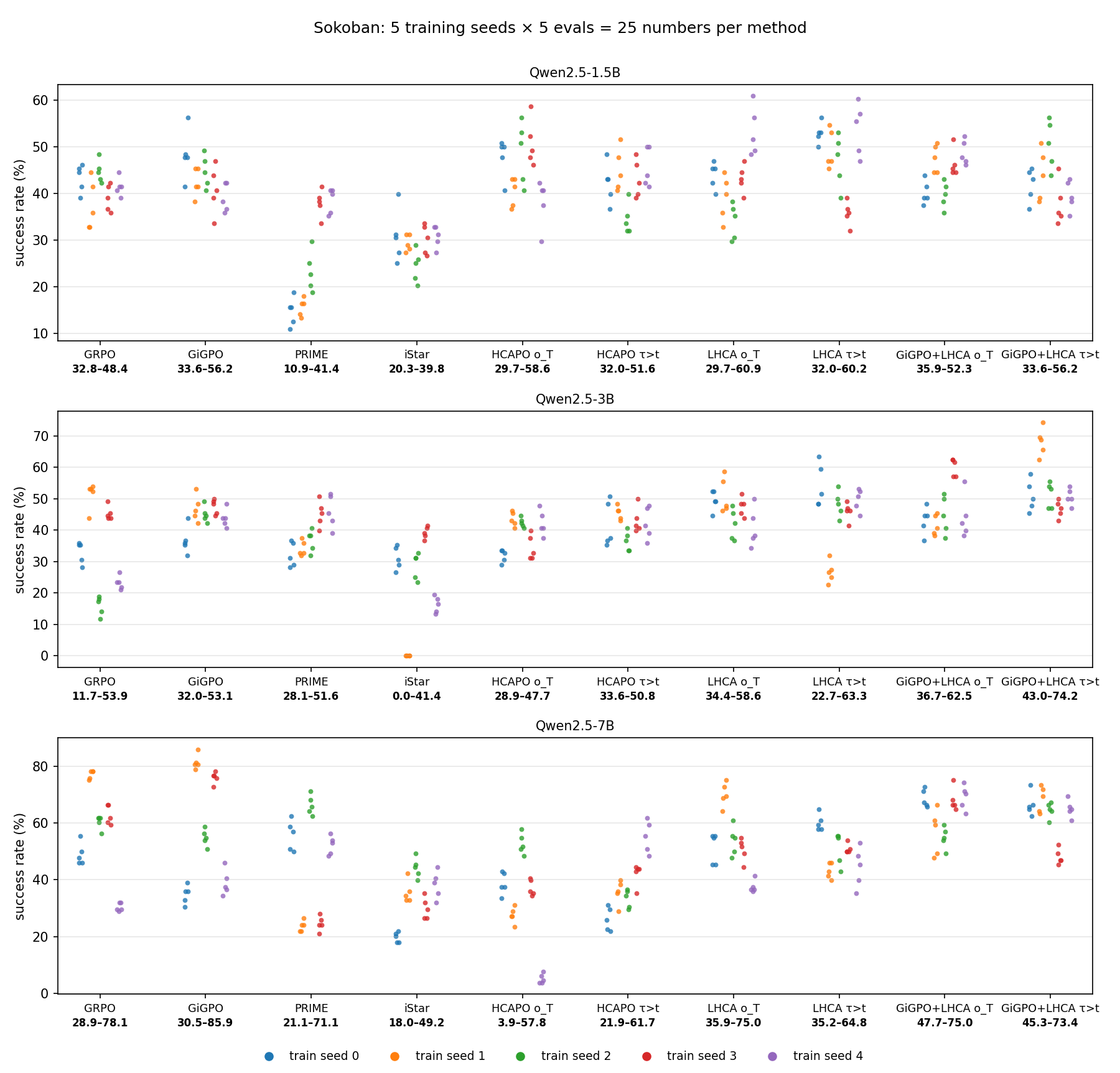}
\label{fig:variance-sokoban}
\end{figure}

\begin{figure}[h!]
\centering
\includegraphics[width=\linewidth]{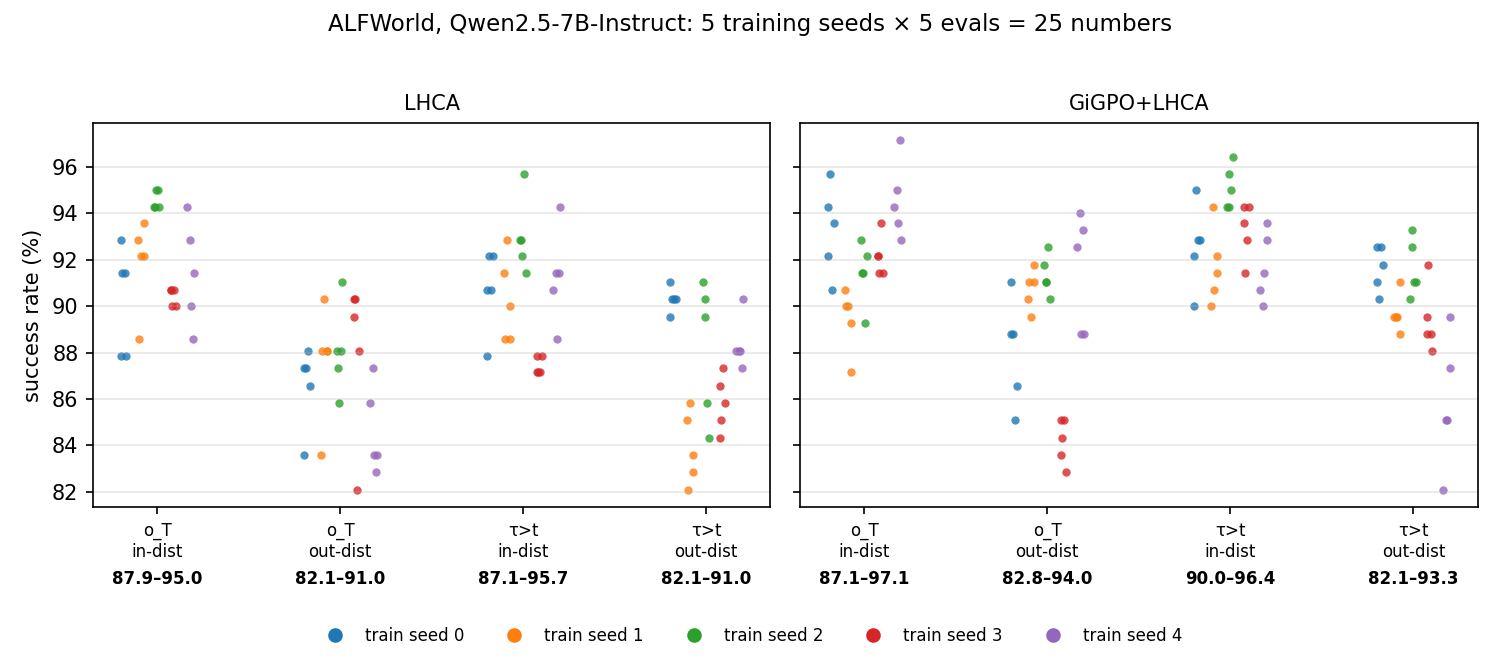}
\caption{Run-to-run variance on ALFWorld with Qwen2.5-7B-Instruct for LHCA and GiGPO+LHCA. Each point is one evaluation (5 evaluations per training seed, colour-coded by seed) on the ID and OOD splits; the numbers under each group give the range of the 25 values.}
\label{fig:variance-alfworld}
\end{figure}

In our training runs with multiple seeds we observe a large variation in performance difference of the final checkpoint. We note down all sources of stochasticity below:
\begin{itemize}
\item Data generation/sampling order (For ALFWorld and Sokoban)
\item Generation variation across multiple turns
\item Evaluation rollout variance
\item Hardware randomness
\end{itemize}
Small differences in early training dynamics translate to different learning trajectories and therefore a wide range of downstream performance. Even with five seeds of training, most confidence intervals overlap, making it hard to separate different methods. Figures \ref{fig:variance-sokoban} and \ref{fig:variance-alfworld} provide a depiction of the variance in runs. Each color denotes a different training seed and points of same color denote multiple evaluation runs.

We see that evals of same training seed cluster and exhibit both intra-cluster and inter-cluster variance. Together, the two stochasticities contribute to each method exhibiting a range of downstream results, which makes it hard to statistically separate different methods. All the methods exhibit this stochasticity, which suggests its not a property of the method, but of training and evaluation. We therefore use an aggregate ranking based statistic to verify improvements \citep{agarwal2021deep}.

\FloatBarrier
\section{Hindsight: $h$ vs $h/\pi$}
\label{app:logh-vs-loghpi}

HCAPO \citep{tan2026hcapo} utilizes hindsight attribution that is $\propto h$, which can be helpful if the variance in the ratio is very high for stable training. In our initial experiments, we saw that $h/\pi$ performs better, therefore we use this for all results Table \ref{tab:logh-vs-loghpi}.

\begin{table}[h]
\centering
\caption{Scoring with the hindsight likelihood $h$ versus the hindsight ratio $h/\pi$ in LHCA, with Qwen2.5-1.5B-Instruct. Success rate (\%), mean $\pm$ standard deviation over training seeds 0, 1 and 2; the higher mean in each comparison is in bold.}
\label{tab:logh-vs-loghpi}
\renewcommand{\arraystretch}{1.1}
\begin{tabular}{ll ccc}
\toprule
& & \multicolumn{2}{c}{ALFWorld} & \\
\cmidrule(lr){3-4}
$\fut{t}$ & Score & ID & OOD & Sokoban \\
\midrule
\multirow{2}{*}{$o_T$} & $h$ & $83.8 \pm 4.6$ & $81.4 \pm 12.3$ & $\mathbf{43.1} \pm 3.3$ \\
 & $h/\pi$ & $\mathbf{87.9} \pm 4.5$ & $\mathbf{85.3} \pm 7.5$ & $39.0 \pm 4.9$ \\
\midrule
\multirow{2}{*}{$\tau_{>t}$} & $h$ & $87.9 \pm 0.8$ & $\mathbf{87.8} \pm 1.1$ & $43.2 \pm 5.9$ \\
 & $h/\pi$ & $\mathbf{90.5} \pm 2.5$ & $84.3 \pm 2.0$ & $\mathbf{49.8} \pm 3.0$ \\
\bottomrule
\end{tabular}
\end{table}

\section{Does hindsight credit degenerate to $1/\pi$?}
\label{app:rho-degeneration}

Follow up work on HCA \citep{harutyunyan2019hindsight} identifies a potential failure mode where, if the future statistic reveals the action in deterministic state-transition setup, the action can be exactly decoded from the future. Then $h(a \mid s, \fut{t}) = 1$ for the current action and the ratio becomes $\hratio = h/\pi = 1/\pi$, and HCA reduces to REINFORCE (\citep{williams1992reinforce}) \citep{meulemans2023cocoa}. The credit signal degenerates to how unlikely the policy found an action instead of how much it affected the outcome. \citet{young2020variancereducedadvantageestimation} suppress contributions from uninformative hindsight terms, and \citet{DBLP:conf/icml/MesnardWVTSHDSH21} constrain the hindsight statistic to carry no information about the agent's actions.

LHCA operates in a setting where each \emph{action} is a full response with a thinking trace followed by the environment action. The future seen by the hindsight model never contains the thinking trace, and the token space of response is too large to recover from the future, so we expect the response-level $h$ to stay well below $1$. Moreover, if the hindsight signal carries no information, LHCA reduces to GRPO with discounting rather than to a $1/\pi$-weighted estimator.

We further empirically analyze our checkpoints for the potential degradation by generating rollouts and scoring with our trained adapters. This degradation mechanism has two signatures: $\log h$ stops depending on $\log \pi$ and $\log \hratio$ becomes perfectly correlated with $-\log \pi$ (correlation $\to 1$). Table~\ref{tab:rhostats} reports both, for the raw ratio and for the
trajectory-normalized ratio that LHCA uses. We see that neither signature appears in most of our settings. The slope of $\log h$ vs $\log \pi$ stays between $0.56$ and $1.38$, and the correlation between $\log \hratio$ and $-\log \pi$ never exceeds $0.64$ raw or $0.31$ after trajectory normalization.

\begin{table}[t]
\small
\centering
\caption{We calculate per-token geometric means $\bar h = \exp(\log h / |y|)$ and $\bar\pi = \exp(\log \pi / |y|)$ for each response $y$. $\beta$ is the OLS slope of $\log \bar h$ on $\log \bar\pi$. Corr is $\mathrm{corr}(\log \hratio, -\log \bar\pi)$ for the raw ratio and for the trajectory-normalized ratio (Norm.). The last column is the fraction of responses with $\bar h > 0.95$. \textbf{Degeneration to $1/\pi$ would give
$\beta \to 0$ and Corr $\to 1$}}
\label{tab:rhostats}
\setlength{\tabcolsep}{5pt}
\begin{tabular}{l l l l r r r c r}
\toprule
& & & & & \multicolumn{2}{c}{Corr} & & \\
\cmidrule(lr){6-7}
Env & Model & Method & Future & $\beta$ & Raw & Norm. & $\bar h$ / $\bar\pi$ (median) & $\bar h > 0.95$ \\
\midrule
ALFWorld & 1.5B & LHCA & $o_T$ & 1.08 & $-0.18$ & $-0.15$ & 0.66 / 0.66 & 0.10 \\
 & & & $\tau_{>t}$ & 1.29 & $-0.11$ & $-0.09$ & 0.62 / 0.73 & 0.06 \\
 & 7B & LHCA & $o_T$ & 0.96 & $0.04$ & $0.10$ & 0.58 / 0.68 & 0.00 \\
 & & & $\tau_{>t}$ & 1.05 & $-0.06$ & $-0.03$ & 0.63 / 0.73 & 0.00 \\
 & 1.5B & GiGPO+LHCA & $o_T$ & 1.38 & $-0.25$ & $-0.23$ & 0.76 / 0.72 & 0.00 \\
 & & & $\tau_{>t}$ & 1.27 & $-0.34$ & $-0.27$ & 0.71 / 0.71 & 0.09 \\
 & 3B & GiGPO+LHCA & $o_T$ & 0.60 & $0.48$ & $0.27$ & 0.62 / 0.78 & 0.02 \\
 & & & $\tau_{>t}$ & 0.56 & $0.64$ & $0.31$ & 0.51 / 0.70 & 0.00 \\
\midrule
Sokoban & 1.5B & LHCA & $o_T$ & 1.01 & $0.10$ & $0.08$ & 0.68 / 0.84 & 0.00 \\
 & & & $\tau_{>t}$ & 0.98 & $0.26$ & $0.23$ & 0.65 / 0.91 & 0.01 \\
 & 7B & LHCA & $o_T$ & 1.22 & $-0.21$ & $-0.19$ & 0.92 / 0.93 & 0.42 \\
 & & & $\tau_{>t}$ & 1.23 & $-0.04$ & $-0.03$ & 0.86 / 0.90 & 0.04 \\
 & 1.5B & GiGPO+LHCA & $o_T$ & 1.14 & $-0.45$ & $-0.38$ & 0.63 / 0.68 & 0.17 \\
 & & & $\tau_{>t}$ & 1.07 & $-0.32$ & $-0.23$ & 0.56 / 0.64 & 0.24 \\
 & 3B & GiGPO+LHCA & $o_T$ & 0.97 & $0.10$ & $0.07$ & 0.62 / 0.71 & 0.09 \\
 & & & $\tau_{>t}$ & 0.91 & $0.27$ & $0.25$ & 0.42 / 0.44 & 0.04 \\
\bottomrule
\end{tabular}
\end{table}

\section{LHCA-Bidirectional Approach}
\label{app:lhca-bidi}

\begin{figure}[h]
\centering
\includegraphics[width=\linewidth]{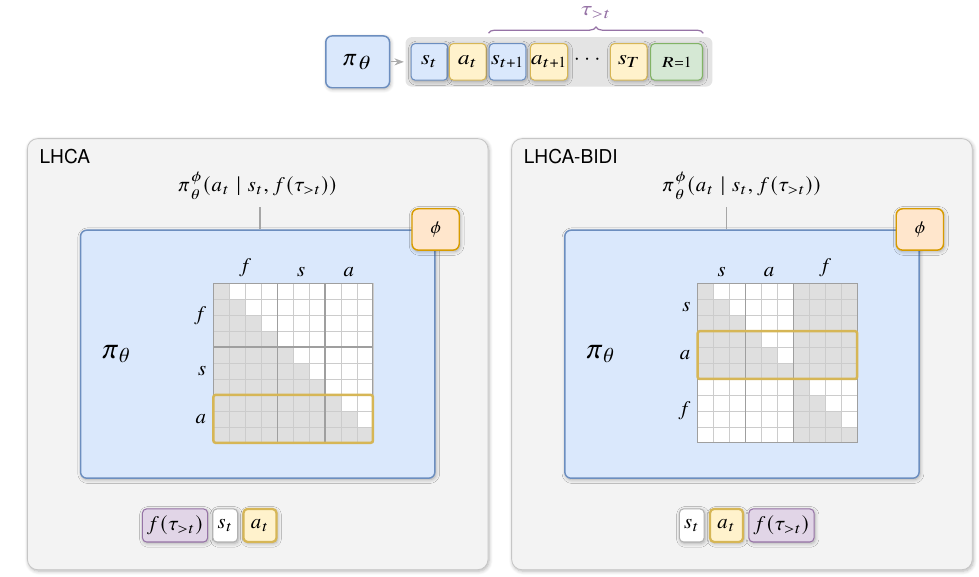}
\caption{Scoring $a_t$ with the hindsight model under the two input layouts. Both score the same likelihood $\pi^{\phi}_{\theta}(a_t \mid s_t, \fut{t})$; the scored action $a_t$ is highlighted in the input and its rows are outlined in each attention mask (rows are queries, columns are keys). \textbf{LHCA:} the future statistic is prepended, $(\fut{t}, s_t, a_t)$, and attention is fully causal. \textbf{LHCA-BIDI:} the future is appended, $(s_t, a_t, \fut{t})$; the state and action tokens attend causally within the trajectory and to every future token, while future tokens attend only to earlier future tokens, so no information about $a_t$ can reach its own next-token targets.}
\label{fig:lhca-bidi}
\end{figure}

Our proposed approach moves the future statistic, $\fut{\tau}$ in front of the $s_t,a_t$ pair, which is not natural for an autoregressive causal model. However, to keep the natural sequence order the policy has to attend to tokens in future, which is also not natural given causal pretraining. We test if the bidirectional approach is able to adapt better with an attention that allows state and action tokens to attend to future statistic, while future attends to itself in causal order. We keep the causal order in $s_t, a_t$ part to not drift too far from causal masking. We dont allow $f$ to attend to $s_t,a_t$ to allow us to compute likelihoods of all actions in one forward pass similar to vanilla LHCA variant. We sketch the difference in attention masking in Figure \ref{fig:lhca-bidi}. On training with this approach, we observe that results are similar to plain causal variant, so we stick to original for simplicity \ref{tab:lhca-bidi}. Plain LHCA removes the natural sequence order and trains the adapter to condition on future statistic in context, whereas LHCA retains the natural sequence order and trains the adapter to condition on future statistic in the later sequence.

\begin{table}[h]
\centering
\caption{LHCA-BIDI compared with GRPO, GiGPO, HCAPO and LHCA: success rate (\%) on ALFWorld (in-distribution and out-of-distribution) and Sokoban with Qwen2.5-1.5B/3B/7B-Instruct. Mean over 5 training seeds; subscripts give the 95\% confidence-interval half-width ($t$-interval). Shaded rows are the reference methods. The best mean in each column is in \textbf{bold} and the second best is \underline{underlined}; tied means are marked alike.}
\label{tab:lhca-bidi}
\setlength{\tabcolsep}{2.5pt}
\renewcommand{\arraystretch}{1.1}
\resizebox{\linewidth}{!}{%
\begin{tabular}{l ccc ccc ccc}
\toprule
& \multicolumn{3}{c}{Qwen2.5-1.5B} & \multicolumn{3}{c}{Qwen2.5-3B} & \multicolumn{3}{c}{Qwen2.5-7B} \\
\cmidrule(lr){2-4} \cmidrule(lr){5-7} \cmidrule(lr){8-10}
& \multicolumn{2}{c}{ALFWorld} & & \multicolumn{2}{c}{ALFWorld} & & \multicolumn{2}{c}{ALFWorld} & \\
\cmidrule(lr){2-3} \cmidrule(lr){5-6} \cmidrule(lr){8-9}
Method & ID & OOD & Sokoban & ID & OOD & Sokoban & ID & OOD & Sokoban \\
\midrule
\rowcolor{gray!12} GRPO & $69.3_{\pm 9.5}$ & $66.5_{\pm 7.9}$ & $41.2_{\pm 3.7}$ & $73.0_{\pm 2.7}$ & $73.1_{\pm 4.1}$ & $33.8_{\pm 18.2}$ & $79.2_{\pm 1.1}$ & $80.1_{\pm 4.8}$ & $\underline{55.9}_{\pm 21.6}$ \\
\rowcolor{gray!12} GiGPO & $84.4_{\pm 9.8}$ & $84.0_{\pm 9.5}$ & $43.0_{\pm 4.4}$ & $\mathbf{89.9}_{\pm 3.7}$ & $\underline{86.9}_{\pm 3.8}$ & $44.0_{\pm 5.4}$ & $86.7_{\pm 6.3}$ & $83.9_{\pm 11.2}$ & $\mathbf{57.2}_{\pm 26.2}$ \\
\rowcolor{gray!12} HCAPO ($o_T$) & $\underline{89.1}_{\pm 3.0}$ & $\mathbf{88.0}_{\pm 4.0}$ & $45.1_{\pm 6.9}$ & $88.3_{\pm 2.0}$ & $84.6_{\pm 2.2}$ & $38.9_{\pm 6.6}$ & $89.0_{\pm 1.5}$ & $84.6_{\pm 4.4}$ & $32.3_{\pm 21.8}$ \\
\rowcolor{gray!12} HCAPO ($\tau_{>t}$) & $87.7_{\pm 3.2}$ & $86.6_{\pm 4.7}$ & $42.1_{\pm 5.5}$ & $85.3_{\pm 10.3}$ & $\mathbf{87.2}_{\pm 3.9}$ & $41.8_{\pm 4.1}$ & $87.9_{\pm 5.3}$ & $87.2_{\pm 4.5}$ & $38.5_{\pm 13.6}$ \\
\rowcolor{gray!12} LHCA ($o_T$) & $88.6_{\pm 4.3}$ & $\underline{87.0}_{\pm 7.3}$ & $42.7_{\pm 8.8}$ & $87.6_{\pm 2.7}$ & $84.3_{\pm 1.9}$ & $\underline{46.1}_{\pm 5.6}$ & $\mathbf{91.4}_{\pm 2.6}$ & $87.6_{\pm 3.6}$ & $52.7_{\pm 14.4}$ \\
\rowcolor{gray!12} LHCA ($\tau_{>t}$) & $\mathbf{90.1}_{\pm 3.2}$ & $86.9_{\pm 4.6}$ & $\mathbf{47.8}_{\pm 9.0}$ & $86.4_{\pm 6.9}$ & $85.8_{\pm 4.1}$ & $45.0_{\pm 13.3}$ & $\underline{91.2}_{\pm 2.6}$ & $87.9_{\pm 2.4}$ & $50.0_{\pm 8.3}$ \\
\midrule
LHCA-BIDI ($o_T$) & $87.1_{\pm 6.1}$ & $86.3_{\pm 4.3}$ & $41.7_{\pm 6.2}$ & $\underline{89.3}_{\pm 1.6}$ & $\mathbf{87.2}_{\pm 3.5}$ & $\mathbf{47.7}_{\pm 4.1}$ & $90.7_{\pm 6.8}$ & $\underline{89.3}_{\pm 5.0}$ & $46.8_{\pm 8.2}$ \\
LHCA-BIDI ($\tau_{>t}$) & $88.0_{\pm 4.3}$ & $86.6_{\pm 5.3}$ & $\underline{46.1}_{\pm 5.5}$ & $86.9_{\pm 3.1}$ & $\underline{86.9}_{\pm 3.5}$ & $43.6_{\pm 6.8}$ & $90.3_{\pm 3.4}$ & $\mathbf{90.1}_{\pm 5.4}$ & $47.5_{\pm 10.0}$ \\
\bottomrule
\end{tabular}%
}
\end{table}

\section{Qwen3 infeasibility}
\label{app:qwen3}

\begin{figure}[h!]
\centering
\includegraphics[width=\linewidth]{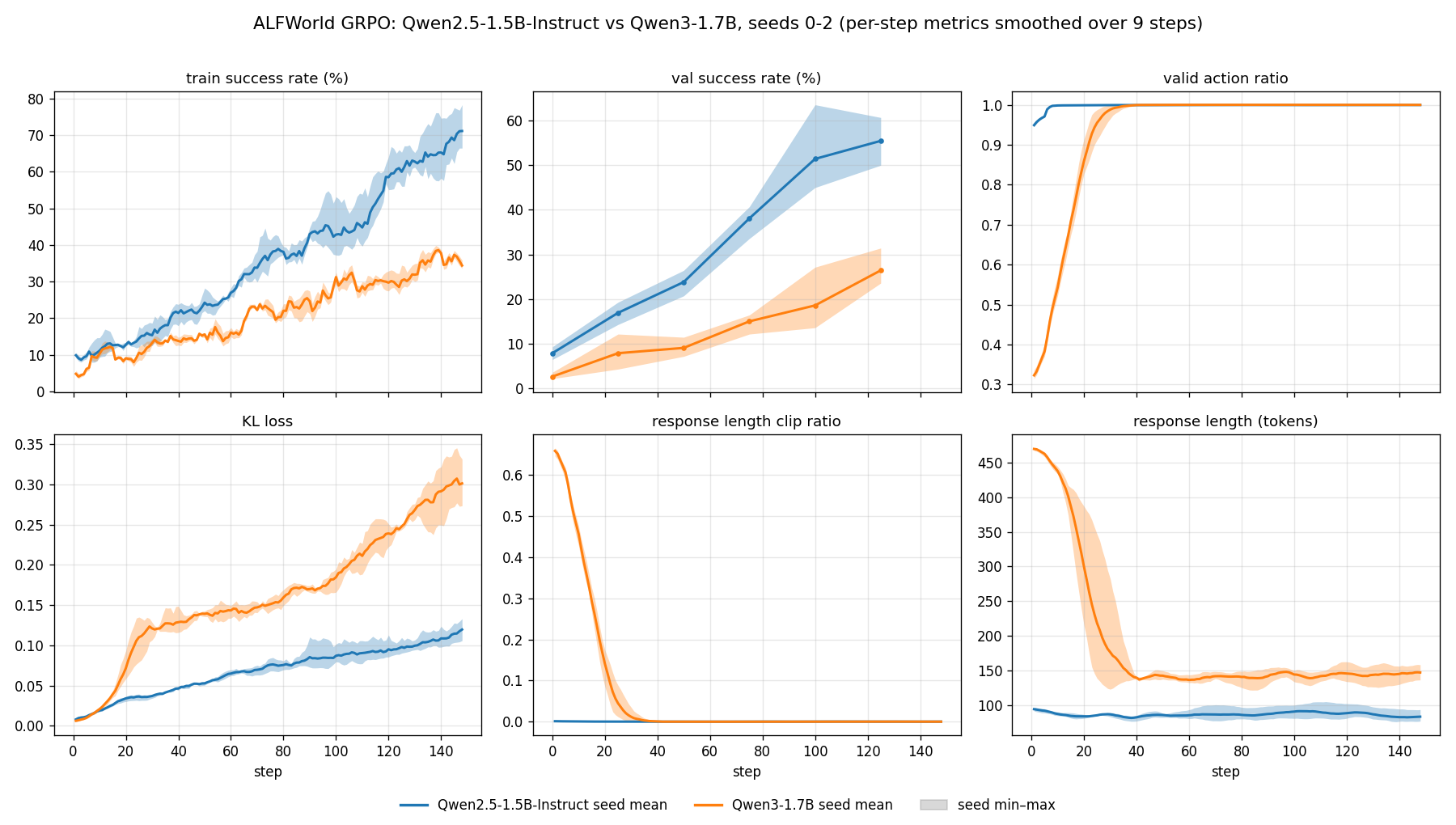}
\caption{GRPO training on ALFWorld with Qwen2.5-1.5B-Instruct and Qwen3-1.7B (seeds 0--2; lines are seed means, shaded regions the seed min--max; per-step metrics smoothed over 9 steps). Panels show train and validation success rate, valid action ratio, KL loss, response length clip ratio, and response length.}
\label{fig:qwen3-vs-qwen25}
\end{figure}

We train Qwen3-1.7B with GRPO on ALFWorld under the same settings as Qwen2.5-1.5B-Instruct with three seeds. Figure~\ref{fig:qwen3-vs-qwen25} plots some of the training metrics for both Qwen2.5 and Qwen3. About $65\%$ of its responses hit the maximum response length and only about a third of its actions are valid. The first ${\sim}40$ training steps are spent shortening responses, after which the clip ratio drops to zero and the valid action ratio reaches one. Qwen3 keeps improving afterwards, but more slowly than Qwen2.5, and the gap widens over training. Table~\ref{tab:qwen3} reports evaluation success at step 150: Qwen3-1.7B scores far below Qwen2.5-1.5B-Instruct on both splits despite being the newer model, and its tight confidence intervals show that the gap is not due to seed noise. Allowing larger maximum response length might remove the initial phase, but will significantly increase compute to perform training.

\begin{table}[h!]
\centering
\caption{ALFWorld success rate (\%) of GRPO over three seeds, reported as median $\pm$ MAD.}
\label{tab:qwen3}
\begin{tabular}{lcc}
\toprule
Model & ID & OOD \\
\midrule
Qwen2.5-1.5B-Instruct & $65.7 \pm 4.3$ & $64.9 \pm 5.2$ \\
Qwen3-1.7B & $33.6 \pm 0.7$ & $32.1 \pm 0.8$ \\
\bottomrule
\end{tabular}
\end{table}

\FloatBarrier
\section{iStar instability}
\label{app:istar-instability}

\begin{figure}[h]
\centering
\includegraphics[width=\linewidth]{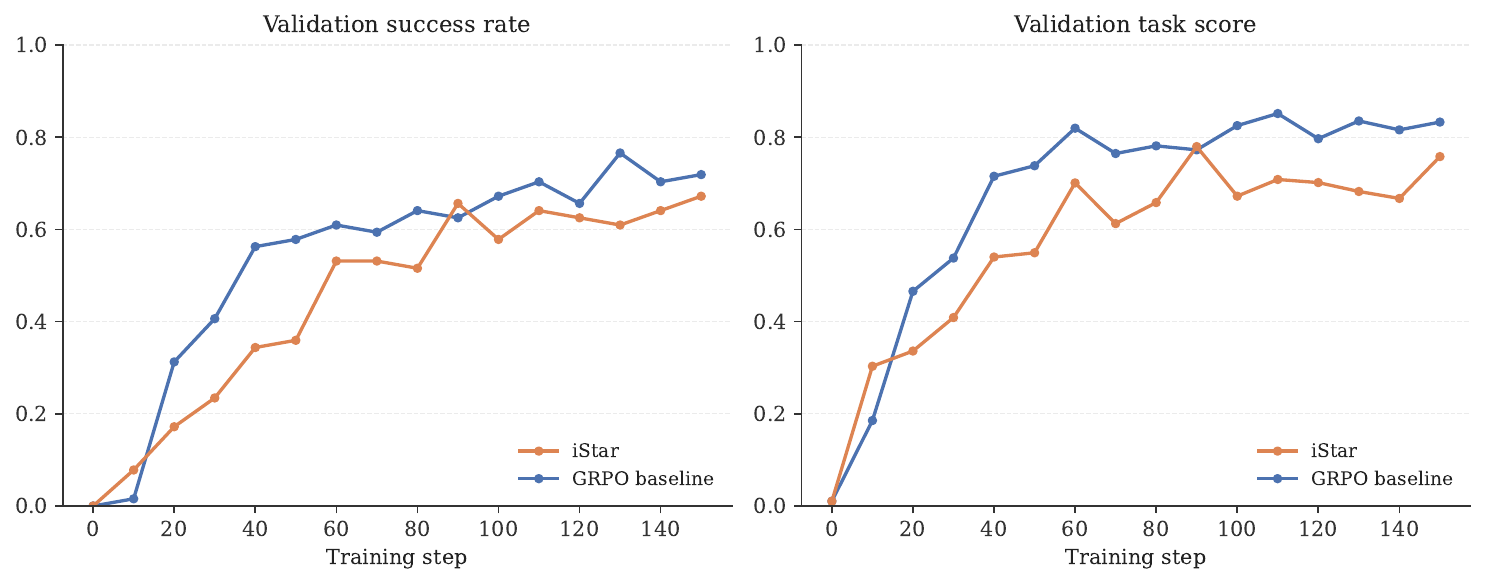}
\caption{iStar training on a task from \citet{liu2026agentic} showing stable training. }
\label{fig:istar-rloo-vs-grpo}
\end{figure}

We implement iStar \citep{liu2026agentic} as a foresight baseline and are able to reproduce stable training using the GRPO+KL setting on the tasks from \citet{liu2026agentic}. We present validation curves in \ref{fig:istar-rloo-vs-grpo}.

\begin{figure}[h]
\centering
\includegraphics[width=\linewidth]{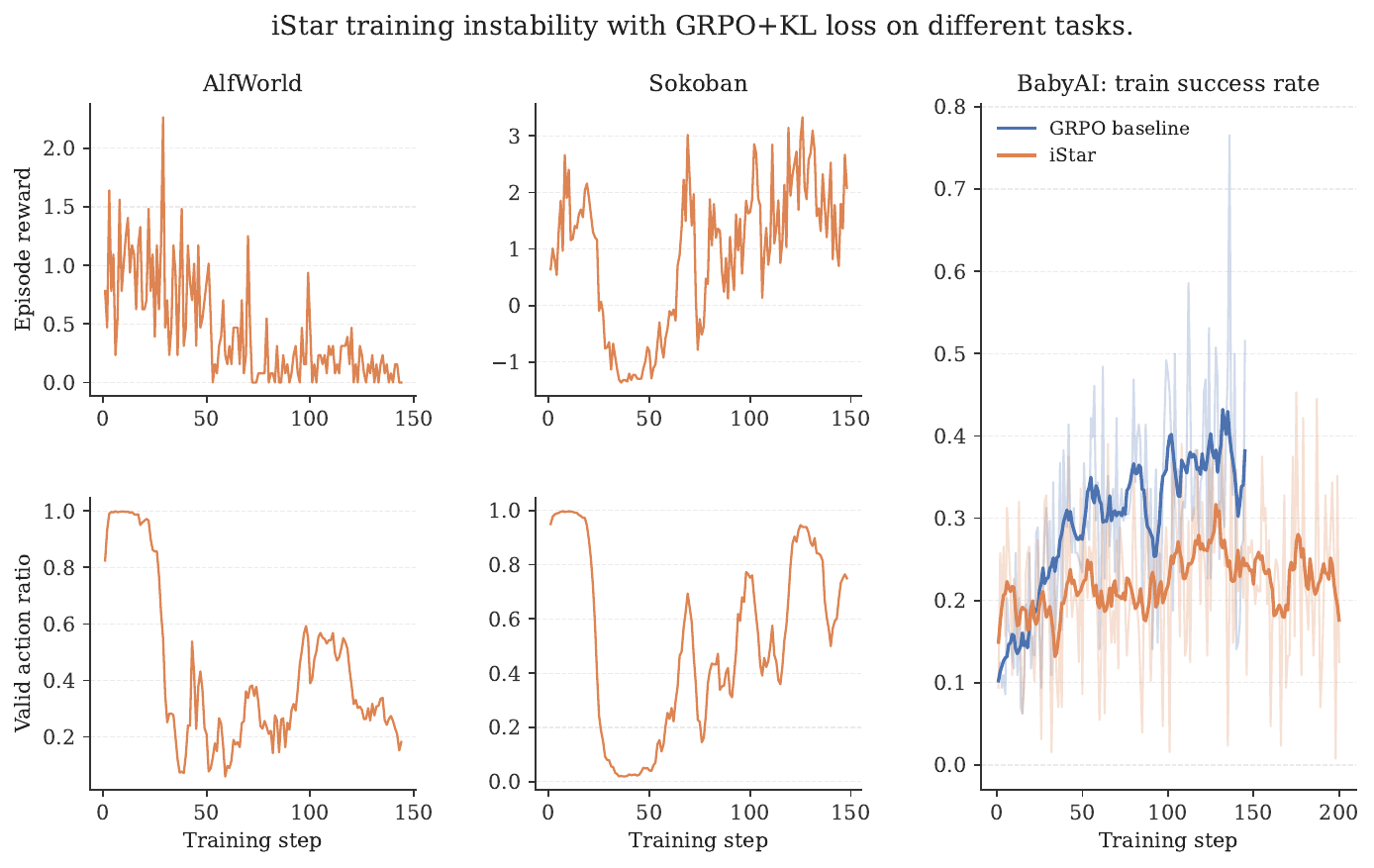}
\caption{iStar training instability across AlfWorld, Sokoban, and BabyAI. \textbf{Left, middle columns:} raw (unsmoothed) episode reward and valid-action ratio for iStar on AlfWorld and Sokoban. \textbf{Right:} BabyAI train success rate for iStar vs.\ the GRPO baseline; faint lines are the raw per-step curves, bold lines are a moving average.}
\label{fig:istar-instability}
\end{figure}

However when we switch to our tasks, Alfworld, Sokoban and BabyAI, we find that iStar is extremely unstable to train (Figure \ref{fig:istar-instability}). We find that the valid-action ratio collapses from near $1.0$ early in training down to a small fraction of the trajectory before partially and noisily recovering, with episode reward tracking the same collapse. BabyAI is comparatively closer to stable, with iStar's smoothed train success rate following a similar noisy trend to the GRPO baseline rather than collapsing outright. The reason for this selective instability is unclear and we leave a thorough investigation of this discrepancy to future work.

\end{document}